\PassOptionsToPackage{table}{xcolor}
\documentclass[11pt]{article}

\usepackage[preprint]{acl}

\usepackage{times}
\usepackage{latexsym}

\usepackage[T1]{fontenc}

\usepackage[utf8]{inputenc}

\usepackage{microtype}
\usepackage{inconsolata}

\usepackage{graphicx}
\usepackage[table,xcdraw]{xcolor}
\usepackage{booktabs}
\usepackage{tabularx}
\usepackage{adjustbox}
\usepackage{multirow}
\usepackage{array}
\usepackage{arydshln}
\usepackage{natbib}
\usepackage{amsmath}
\usepackage{hyperref}
\usepackage{algorithm}
\usepackage[noend]{algpseudocode}
\usepackage{appendix}

\usepackage{amssymb}

\usepackage{listings}
\usepackage[most]{tcolorbox}
\usepackage{float}
\usepackage{placeins}

\usepackage{dashrule}

\newcommand{\rev}[1]{#1}

\lstdefinestyle{promptstyle}{
  basicstyle=\ttfamily\footnotesize,
  breaklines=true,
  breakatwhitespace=true,
  breakindent=0pt,
  breakautoindent=false,
  postbreak={},
  columns=fullflexible,
  keepspaces=true,
  showstringspaces=false,
  aboveskip=0pt,
  belowskip=0pt,
  escapeinside={(*@}{@*)},
  literate={–}{{\textendash}}1
}

\newtcolorbox{promptbox}[1]{
  enhanced, colback=white, colframe=black,
  coltitle=white, colbacktitle=black,
  fonttitle=\bfseries\small, title={#1},
  boxrule=0.7pt, arc=0pt, outer arc=0pt,
  left=7pt, right=7pt, top=7pt, bottom=10pt,
  sharp corners
}

\newcommand{\aref}[1]{\hyperref[#1]{Appendix~\ref*{#1}}}

\newcommand{\promptitem}[1]{\par\textbf{\small #1}\par\vspace{4pt}}
\newcommand{\promptsep}{\par\vspace{8pt}\hrule\vspace{10pt}}

\title{Healing Without Forgetting: Uncovering and Mitigating Catastrophic Forgetting in Multilingual and Low Resource Medical Language Models}

\author{
  \textbf{Adrián Sánchez-Freire}\textsuperscript{*}, \textbf{Mikel Idoyaga}\textsuperscript{*}, \textbf{Maitane Urruela}\textsuperscript{*}, \\
  \textbf{Ane G. Domingo-Aldama}, \textbf{Iker De la Iglesia}, \textbf{Ander Barrena} \\
  HiTZ Basque Center for Language Technology \\
  University of the Basque Country (EHU) \\
  {\small\texttt{\{adrian.sanchez, mikel.idoyaga, maitane.urruela,}} \\
  {\small\texttt{ane.garciad, iker.delaiglesia, ander.barrena\}@ehu.eus}}
}

\begin{document}
\maketitle
\begingroup
\renewcommand{\thefootnote}{*}
\footnotetext{Equal contribution.}
\endgroup
\begin{abstract}
Multiple-choice question answering (MCQA) dominates the evaluation of medical Large Language Models (LLMs), yet general-purpose and medically adapted models often score similarly, and medical adaptation risks catastrophic forgetting, degrading instruction following and multilingual abilities. We introduce Med2DBench, a two-dimensional evaluation framework. Its first dimension, Adversarial MCQA, evaluates each dataset under a relaxed reference setting and three adversarial settings requiring strict answer formats. Its second dimension is a Medical Arena, where models generate the hidden correct answer and are ranked through pairwise battles judged by string similarity and scored with Elo. We also propose two metrics, the instruction-following gap (IFgap) and Catastrophic Forgetting Degradation (CFD), which quantify the accuracy lost under format requirements. Our results show that relaxed MCQA accuracy hides large differences between models, and that continued pretraining with general instructions and model merging preserves instruction following capabilities. Following this principle, we develop a \textit{Qwen-3.5}-based family of multilingual medical LLMs comprising 4B- and 27B-parameter variants. These models establish a new state of the art across medical Basque, English, Spanish, and Chinese, while preserving strong instruction-following capabilities and outperforming larger models.
\end{abstract}

\section{Introduction}

Multiple-choice question answering (MCQA) is a popular and straightforward way to evaluate Large Language Models (LLMs) on medical tasks. These benchmarks provide a valuable common reference point, but they reduce evaluation to selecting the correct option. As a result, general-purpose and medically adapted LLMs often obtain similar scores, which calls the usefulness of medical adaptation into question~\citep{marmoka,jeong2024medical}. Moreover, strong MCQA performance does not guarantee that a model can handle real clinical applications, where tasks are more complex and require following extensive and detailed instructions.

This concern is compounded by catastrophic forgetting: continued training on domain-specific data can improve medical capabilities while degrading instruction following (IF) and multilingual abilities. The problem is especially pronounced in multilingual models, where optimizing one language, particularly a low-resource one, may come at the expense of others, specially due to limited training data~\citep{paloma}.

In this work, we introduce Med2DBench, a two-dimensional (2D) evaluation framework. The first dimension is adversarial MCQA: every dataset is evaluated in four settings, a relaxed reference and three adversarial ones that require a strict answer format or make the model infer the format from few-shot examples. The second dimension is a medical arena, in which models must generate the hidden correct answer rather than select it, and are ranked through pairwise battles scored with Elo ratings. Battles are decided by a deterministic, language-independent string-similarity judge, which we validate against human annotators. We introduce two IF metrics: Instruction-Following gap (IFgap) measures accuracy loss under format constraints, while Catastrophic Forgetting Degradation (CFD) measures how much this gap increases after medical adaptation relative to the backbone.

Beyond evaluating existing models, we introduce and evaluate a new family of multilingual medical LLMs. We identify a training strategy that improves medical and multilingual performance while preserving IF capabilities and apply it to a \textit{Qwen-3.5}-based model family~\citep{qwen3.5} comprising 4B- and 27B-parameter variants. Compared with their respective backbone models, our models achieve substantial improvements in Basque, while preserving performance in English, Spanish, and Chinese, as well as general IF capabilities and reasoning. Our models establish a new state of the art among medical LLMs, substantially outperforming existing, larger alternatives.

Our models and evaluation framework are available upon request.

\section{Related Work} \label{sec:related-work}

\begin{table*}[tb!]
\centering
\renewcommand{\arraystretch}{1}
\resizebox{1.0\linewidth}{!}{%
\begin{tabular}{lccccccc}
\cline{1-8}

& Ultramedical
& HuatuoGPT-o1
& CURE-Med
& MedGemma
& Aloe Beta
& \rev{Baichuan-M2}
& Marmoka \\ \hline

Backbone
& Llama3.1
& Llama3.1-Qwen2.5
& Qwen2.5 Instruct
& Gemma 3
& Llama3.1-Qwen 2.5
& \rev{Qwen2.5}
& Llama3.1 Instruct \\

Parameters
& 8B
& 7B-8B-70B-72B
& 7B-32B
& 4B-27B
& 7B-8B-70B-72B
& 32B
& 8B \\

Training corpora
& --
& --
& --
& image and text
& --
& \rev{medical and general text}
& 26B$_{en}$ - 1B$_{es}$ \\

SFT samples
& 600K
& 49K
& 12.6K
& 399K-443K
& 2M
& \rev{2M}
& 1.4M$_{en}$-310K$_{es}$\\

Training languages
& en
& en-zh
& 13 langs
& en
& en
& en-zh
& en-es \\

MCQA instructions
& {\color[HTML]{009901}$\checkmark$}
& {\color[HTML]{009901}$\checkmark$}
& {\color[HTML]{FE0000}X}
& {\color[HTML]{009901}$\checkmark$}
& {\color[HTML]{009901}$\checkmark$}
& \rev{n/r}
& {\color[HTML]{FE0000}X} \\

Medical open-answer
& {\color[HTML]{009901}$\checkmark$}
& {\color[HTML]{009901}$\checkmark$}
& {\color[HTML]{009901}$\checkmark$}
& {\color[HTML]{009901}$\checkmark$}
& {\color[HTML]{009901}$\checkmark$}
& {\color[HTML]{009901}$\checkmark$}
& {\color[HTML]{FE0000}X} \\

Year
& 2024
& 2024
& 2026
& 2025-2026
& 2024
& 2025
& 2026 \\

Continual pretraining
& {\color[HTML]{FE0000}X}
& {\color[HTML]{FE0000}X}
& {\color[HTML]{FE0000}X}
& {\color[HTML]{009901}$\checkmark$}
& {\color[HTML]{FE0000}X}
& {\color[HTML]{009901}$\checkmark$}
& {\color[HTML]{009901}$\checkmark$} \\

Alignment / RL
& {\color[HTML]{009901}$\checkmark$}
& {\color[HTML]{009901}$\checkmark$}
& {\color[HTML]{009901}$\checkmark$}
& {\color[HTML]{009901}$\checkmark$}
& {\color[HTML]{009901}$\checkmark$}
& {\color[HTML]{009901}$\checkmark$}
& {\color[HTML]{FE0000}X} \\

Model Merging
& {\color[HTML]{FE0000}X}
& {\color[HTML]{FE0000}X}
& {\color[HTML]{FE0000}X}
& {\color[HTML]{FE0000}X}
& {\color[HTML]{009901}$\checkmark$}
& {\color[HTML]{FE0000}X}
& {\color[HTML]{009901}$\checkmark$} \\
\bottomrule
\end{tabular}%
}
\caption{Overview of state-of-the-art medically adapted models. All models undergo supervised fine-tuning (SFT), which is omitted from the figure for clarity. Grouped variants share the same values unless otherwise specified. \rev{n/r: not reported.}}
\label{table:sota}
\end{table*}

Medical adaptation has largely followed four strategies, increasingly used in combination: continued or domain-adaptive pretraining (CPT/DAPT) on biomedical text, supervised instruction tuning (SFT), reinforcement learning (RL) or preference optimization (PO), and model merging (see~\autoref{table:sota}).

\textbf{The first group combines SFT with RL}, differing mainly in corpus scale and supervision type. \textit{UltraMedical} applies SFT to base \textit{Llama-3} models on roughly 410K medical and 190K general instructions, followed by medical preference learning, keeping general-domain data to limit capability loss~\citep{ultramedical}. \textit{HuatuoGPT-o1} (all sizes) uses a much smaller corpus (40k) and shifts from answer imitation to reasoning, with \textit{Llama-3.1-8B} (English) and \textit{Qwen-2.5-7B} (English--Chinese) branches~\citep{huatuo}. \textit{CURE-Med} uses no MCQA instructions and targets multilingual reasoning with code-switching-aware SFT and RL from high- to lower-resource languages on \textit{Qwen-2.5-Instruct}~\citep{curemed}.

\textbf{The second group relies on CPT.} \textit{MedGemma} combines domain exposure with distillation and RL: the 4B multimodal model receives additional medical image--text pretraining with replay of general data before post-training, whereas the 27B text-only model is adapted through post-training alone~\citep{medgemma, medgemma15}. \textit{Baichuan-M2} adapts \textit{Qwen-2.5-32B} to the medical domain through mid-training, followed by multi-stage RL with a large verifier system that includes patient simulators~\citep{baichuan-m2}.

\textbf{The third group uses model merging.} \textit{Aloe} adapts base \textit{Llama-3.1} and \textit{Qwen-2.5} models using a substantially larger SFT mixture that includes MCQA instructions, merges the resulting medical checkpoint with the corresponding general instruction model, and then applies safety-oriented PO~\citep{aloe}. \textit{Marmoka} follows a retention-first strategy for English and Spanish, interleaving medical CPT with general instruction examples and merging independently adapted runs, without a medical-SFT stage or MCQA instructions~\citep{marmoka}.

\textbf{Language mixing and multilingual adaptation.} Language mixing (specially beyond English) affects performance and is closely tied to how multilingual knowledge is acquired during domain adaptation~\citep{langmixrlm, langmixbilingual, tracing}. The Basque \textit{Latxa} study illustrates this: although not clinical, it showed that starting from an instruction-tuned \textit{Llama-3.1} and combining Basque CPT with English instruction data outperformed rebuilding IF from a base model in human preference evaluation~\citep{latxa}.

\textbf{Reasoning.} Beyond knowledge recall, a growing line of work targets medical reasoning, using large-scale reasoning data and dialogue-grounded supervision~\citep{reasonmed, app}, as well as reasoning in small language models, where gains can be superficial and model merging helps~\citep{thinkslm, superficial}.

Finally, medical LLM \textbf{evaluation} remains dominated by MCQA, yet domain-adapted and general models often score similarly, questioning the value of either the adaptation or the benchmarks~\citep{marmoka, jeong2024medical, griot2025pattern}. This has motivated work that examines what MCQA measures and separates reasoning from knowledge~\citep{remedqa, reasoningknowledge}, and alternatives such as open-ended, risk-oriented, and behavioral evaluation~\citep{automedeval, medriskeval, devise}. Pairwise arenas offer a complementary paradigm, ranking generated responses through blinded head-to-head comparison~\citep{chiang2024chatbot}.

\section{Med2DBench: A Two-Dimensional Evaluation Framework}\label{sec:med2dbench}

\begin{figure}[t]
\centering
\begin{tikzpicture}[
    font=\scriptsize,
    quad/.style={align=center, text width=2.8cm, inner sep=1pt,
                 execute at begin node={\hyphenpenalty=10000}}
]
  \fill[green!15] (0,1.7) rectangle (3,3.4);
  \fill[red!15]   (3,0)   rectangle (6,1.7);
  \draw[dashed, gray] (3,0) -- (3,3.4);
  \draw[dashed, gray] (0,1.7) -- (6,1.7);
  \draw[<-, thick] (-0.2,0) -- (6.2,0);
  \draw[->, thick] (0,0) -- (0,3.6);
  \node[below] at (3,-0.05)
      {\scriptsize Dim.~2: Arena Elo (recall)};
  \node[rotate=90, above] at (-0.05,1.7)
      {\scriptsize Dim.~1: MCQA accuracy (recognition)};
  \node[quad] at (1.5,2.55)
      {\textbf{Knows and generates}\\ correct answers, robust to the format};
  \node[quad] at (4.5,2.55)
        {\textbf{Recognizes, cannot generate}\\ MCQA performance relies on seeing
       the options};
  \node[quad] at (1.5,0.85)
      {\textbf{Generates, but format-fragile}\\ knows the answers, loses them to
       format demands};
  \node[quad] at (4.5,0.85)
      {\textbf{Weak on both axes}\\ limited usable medical knowledge};
\end{tikzpicture}
\caption{Conceptual view of Med2DBench.}
\label{fig:med2d-plane}
\end{figure}
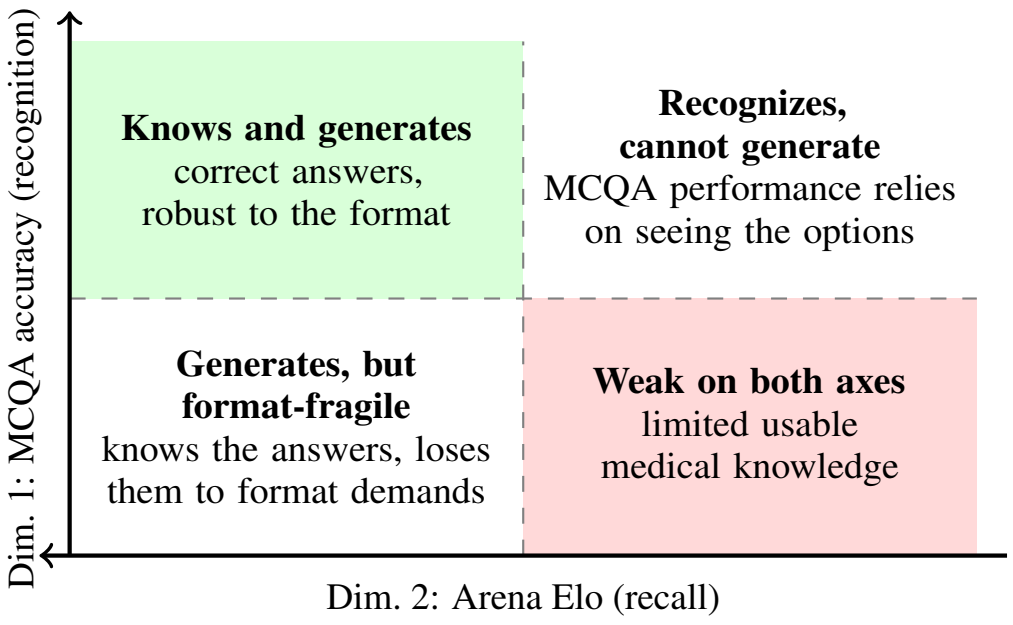

Standard MCQA obscures actual medical knowledge assessment with two artifacts: formatting failures and mere option recognition. \textbf{Med2DBench} disentangles these effects by evaluating models across two complementary dimensions, mapping their true performance onto a 2D plane (\autoref{fig:med2d-plane}):

\begin{description}
    \item [Dimension 1: recognition under format pressure.] Accuracy on MCQA as the answer format becomes progressively harder (\autoref{sec:adv-mcqa}).
    \item [Dimension 2: answer generation.] The ability to write the correct answer without seeing it among the options, measured with an Elo rating in a Medical Arena (\autoref{sec:arena}).
\end{description}

Neither dimension measures a single capability. Both depend on medical knowledge, IF, and in-context learning (ICL).

\subsection{Dimension 1: Recognition under Format Pressure}\label{sec:adv-mcqa}

The first dimension asks whether a model can identify the correct answer in four settings that form a ladder of increasing format demand:
\begin{description}

    \item[Relaxed] (\texttt{relax}) is the reference setting. The chosen option is extracted from the output with regular expressions.
    
    \item [Strict identifier] (\texttt{strict}) asks the model to output
    only the letter of the chosen option. Any other output is counted as
    incorrect~\citep{marmoka}.

    \item [Inferred structured output] (\texttt{structure}) shuffles choices, replaces keys with random alphanumeric strings, and appends a ``none of the above'' option, inspired by \citet{wicked}. Without explicit schema instructions, models must infer the target JSON format via five few-shot demonstrations (\autoref{app:prompts}).

    \item [Inferred transformed identifier] (\texttt{transform}) extends \texttt{structure}, but models must infer an unprompted string transformation from the examples and apply it to the identifier. For each prompt, we sample a consistent operation: affixation, spacing, case shifting, reversal, duplication, or bracketing.
    
\end{description}

We evaluate the final text generated by the model, not the probability assigned to each option. For reasoning models, the reasoning trace is discarded.

\subsection{Dimension 2: Recall in a Medical Arena}\label{sec:arena}
 
The second dimension measures whether a model can produce the correct answer when it is not shown among the options. Each model writes the hidden option, and the models are ranked through pairwise battles whose outcomes are aggregated into Elo ratings~\citep{elo1978rating}\footnote{All models start with a rating of 1500, and after each battle the ratings are updated with a $K$-factor of 10.} (\autoref{alg:arena}). Since Elo ratings are relative, only models from the same arena are comparable.

Let $q = (x_q, O_q)$ be a question with stem $x_q$ and options
$O_q = (o_1, \dots, o_k)$, of which $o_c$ is correct. Its masked version replaces
$o_c$ with a placeholder:
\begin{equation*}\label{eq:mask}
\tilde{q} = (x_q, \tilde{O}_q), \quad \text{where } \tilde{O}_q = O_q[o_c \gets \langle\textsc{mask}\rangle].
\end{equation*}

Model $m$ generates $a_{m,q} = m(\mathcal{D}, \tilde{q})$ from $\tilde{q}$ and
five demonstrations $\mathcal{D}$, masked questions paired with their hidden
answers, which are the only specification of
the task and format. The incorrect options also constrain the form of $a_{m,q}$:
since they tend to share length and style with the gold answer $g_q = o_c$, they make $a_{m,q}$ directly comparable.

\paragraph{Battle outcome.}
Each answer is scored as $s_{m,q} = \textsc{QRatio}(a_{m,q}, g_q) \in [0, 100]$
with RapidFuzz~\citep{rapidfuzz}. In a battle between models $i$ and $j$ on $q$,
only an answer reaching a threshold $\tau$ can win:
\begin{equation}\label{eq:outcome}
\small
S_i =
\begin{cases}
1   & \text{if } s_{i,q} > s_{j,q} \text{ and } s_{i,q} \geq \tau,\\
0   & \text{if } s_{j,q} > s_{i,q} \text{ and } s_{j,q} \geq \tau,\\
0.5 & \text{otherwise (tie)}.
\end{cases}
\end{equation}
We set $\tau = 90$ so that only near-exact matches can win; thresholds of 60, 70, and 80 also accept partly correct answers but leave the top-ranked models unchanged. String similarity suits short gold answers and, unlike an LLM judge, is deterministic, cheap enough to score every answer, and language-independent, relevant for Basque, where LLM judges are less reliable~\citep{ponce2026judging}.
 
\begin{algorithm}[ht]
\small
\captionsetup{font=small}
\caption{Medical Arena ranking.}
\label{alg:arena}
\begin{algorithmic}[1]
\Require models $\mathcal{M}$; questions $\mathcal{Q}$; similarity scores
  $s_{m,q}$; $\tau = 90$; $K = 10$; $N = 10^7$ 
\Ensure mean and standard deviation of each rating
\State $R_m \gets 1500$ for all $m \in \mathcal{M}$;\; $\mathcal{H} \gets \emptyset$ \Comment{rating history}
\For{$t = 1, \dots, N$}
  \If{$t \leq N/2$}
    \State $(i, j) \gets$ random pair of models
  \Else
    \State $(i, j) \gets$ \Call{SwissPair}{$\mathcal{M}, R$}
      \Comment{similar ratings}
  \EndIf
  \State $q \gets$ random question from $\mathcal{Q}$
  \State $S_i \gets$ Eq.~\eqref{eq:outcome};\; $S_j \gets 1 - S_i$
  \State update $R_i$ and $R_j$
  \If{$t \bmod 100 = 0$}
    \State $\mathcal{H} \gets \mathcal{H} \cup \{R\}$
      \Comment{snapshot of all ratings}
  \EndIf
\EndFor
\State \Return mean and std.\ of each $R_m$ over $\mathcal{H}$
\end{algorithmic}
\end{algorithm}

\paragraph{Human validation.} 
Five human annotators independently judged 50 battles stratified by the judge's verdict (25 ties, the most frequent outcome, and 25 with a winner), seeing only the gold answer and the two anonymized answers. The judge agrees with them almost as much as they agree with each other (\autoref{tab:judge-agreement}). Its disagreements with the majority mostly come from $\tau$ rejecting correct answers with minor wording differences (e.g., an added article).

\begin{table}[th!]
\centering
\small
\begin{tabular}{@{}lcc@{}}
\toprule
Comparison & $\kappa$ & Agreement (\%) \\
\midrule
Among annotators                & 0.92$^{a}$ & 95.2 \\
Judge vs.\ each annotator (mean) & 0.90$^{b}$ & 93.6 \\
Judge vs.\ majority vote         & 0.90$^{b}$ & 94.0 \\
\bottomrule
\end{tabular}
\caption{Judge and annotator agreement on 50 arena battles ($\tau = 90$). Agreement among annotators is averaged over all pairs. $^{a}$Fleiss' $\kappa$~\citep{fleiss1971measuring}; $^{b}$Cohen's $\kappa$~\citep{cohen1960coefficient}.}
\label{tab:judge-agreement}
\end{table}

\subsection{Interpreting and Extending Med2DBench}\label{sec:axis-interp}

We first interpret the two axes in~\autoref{sec:axis-reading} and then use the same scores to measure what a model loses when it is adapted in~\autoref{sec:cfd}.

\subsubsection{Reading the Two Axes}\label{sec:axis-reading}

A model can answer a medical question by \emph{recognition}, identifying the
correct answer among a set of candidates, or by \emph{recall}, producing it
without them. The first axis measures recognition and the second recall.
Neither measures knowledge alone: both also depend on IF and ICL, in different proportions.

\paragraph{Decomposing the first axis.}
Let $\mathrm{Acc}^{\ell}_{v}(m)$ be the accuracy of model $m$ in setting $v$ and
language $\ell$, and
$V = \{\texttt{strict}, \texttt{structure}, \texttt{transform}\}$. All settings
ask the same questions, so the knowledge they require stays roughly constant
while the format demand increases. $\mathrm{Acc}^{\ell}_{\texttt{relax}}(m)$
therefore approximates what the model knows, and for each $v \in V$ the gap
\begin{equation}\label{eq:gap}
\Delta^{\ell}_{v}(m) = \mathrm{Acc}^{\ell}_{\texttt{relax}}(m)
- \mathrm{Acc}^{\ell}_{v}(m)
\end{equation}
measures how much of that knowledge is lost to the format: to IF in
\texttt{strict}, where the format is stated, and to ICL in \texttt{structure} and
\texttt{transform}, where it is inferred. The attribution is approximate, since
the last two settings also shuffle the options and add ``none of the above'', which may change the difficulty of the question itself.

We summarize these losses as the \emph{instruction-following gap},
\begin{equation}\label{eq:ifgap}
\small
\mathrm{IFgap}_{\ell}(m) = \frac{1}{|V|}\sum_{v \in V}\Delta^{\ell}_{v}(m)
\in [-100, 100],
\end{equation}
which covers both explicit (IF) and inferred (ICL) format demands. Lower is better: zero means that the format costs no accuracy.

For external validation, English IFgap correlates negatively with IFEval scores~\citep{zhou2023instructionfollowing} (Spearman's $\rho = -0.90$, $p = 0.042$), unlike relaxed accuracy ($\rho = -0.20$) (\autoref{app:ifeval}).

\paragraph{Reading the plane.} 
\autoref{fig:med2d-plane} summarizes the four resulting profiles, with quadrants defined relative to the evaluated models. The two uncolored quadrants are the ones that MCQA alone misjudges: it overestimates the usable knowledge of models that recognize answers but cannot recall them, and underestimates that of models that recall answers but are format-fragile. For the latter, a high IFgap confirms the diagnosis, and the gaps $\Delta^{\ell}_{v}$ show whether IF or ICL is the limiting capability.

\subsubsection{Capability Loss under Adaptation}\label{sec:cfd}

Med2DBench scores also allow comparing an adapted model $m$ with its backbone $b$, revealing what an adaptation, such as medical domain one, costs beyond medical knowledge~\citep{doll-etal-2026-continual,marmoka}. 

The \emph{Catastrophic Forgetting Degradation} (\textbf{CFD}) measures how adaptation changes the IFgap:
\begin{equation}\label{eq:cfd}
\small
\mathrm{CFD}_{\ell}(m) = \mathrm{IFgap}_{\ell}(m) - \mathrm{IFgap}_{\ell}(b)
\in [-200, 200].
\end{equation}
A positive CFD means that adaptation has widened the gap and a negative one that it has narrowed it, so lower is better. We compute it per language, since adaptation may affect languages differently. Since CFD is relative to the backbone, a positive value does not imply that the adapted model performs worse overall, as a knowledge gain can outweigh the format loss.

\subsection{Evaluation Datasets}\label{sec:datasets}

Medical knowledge is evaluated in English (5 datasets), Chinese (2), Spanish (4),
and Basque (1)\footnote{\textbf{English}: CasiMedicos, MedMCQA, MedQA, CareQA, and MMLU; \textbf{Chinese}: MedQA and MMLU; \textbf{Spanish}: CasiMedicos, CareQA, med\_exams, and MMMLU; \textbf{Basque}: med\_exams. From MMLU and MMMLU we keep only medically relevant subjects, such as medicine, clinical knowledge, anatomy, genetics, biology, and psychology.}, using clinical cases and questions from medical licensing, entrance, and healthcare public service examinations. 
Since Basque is our low-resource target language, we also evaluate its general capabilities\footnote{Local and global knowledge (BertaQA), language proficiency (EusProficiency), and reading comprehension (EusReading).}, which extends the capability-loss analysis of~\autoref{sec:cfd} beyond format following.

To account for variability in model reasoning and generation, we conducted five runs on each dataset and report the mean and standard deviation for each metric. Descriptions, references, sizes, and answer options are given in~\autoref{sec:anex_datasets_bench}.

\section{Examining Existing Medical Models}\label{sec:examining}

We use Med2DBench to examine whether existing medical specialization strategies improve medical performance without substantially degrading IF. We start with the \textit{Llama-3.1-8B} family in English, which offers a broad set of medical adaptations trained with different strategies; models that already performed poorly in \citet{marmoka} are excluded. We then extend the analysis to other languages and backbones (\autoref{table:current_models}; per-setting results and analysis in~\aref{annex:existing_mm}).

\begin{table}[t]
\centering
\newcommand{\gc}{\cellcolor[HTML]{B6D7A8}}
\resizebox{\columnwidth}{!}{%
\begin{tabular}{@{}lccc!{\vrule width \arrayrulewidth}cc@{}}
\toprule
\textbf{Model} & Relax & Avg. & Elo & IFgap $\downarrow$ & CFD $\downarrow$ \\
\hline
\multicolumn{6}{@{}l}{\textit{English}} \\
\rowcolor{gray!15} Llama3.1 (8B) & 66.55 & 53.85 & \rev{1653} & 16.93 & -- \\
Aloe & \gc\textbf{68.92} & 53.23 & \gc \rev{1682} & 20.92 & 3.99 \\
HuatuoGPT-o1 & \gc 66.89 & 29.84 & \rev{1414} & 49.40 & 32.47 \\
Marmoka-en & 65.67 & \gc\textbf{54.66} & \gc\textbf{\rev{1723}} & \gc\textbf{14.68} & \gc\textbf{-2.25} \\
UltraMedical & 63.49 & 21.79 & \rev{1026} & 55.60 & 38.67 \\
\rowcolor{gray!15} Qwen2.5 (7B) & 71.82 & \textbf{58.98} & 1640 & \textbf{17.13} & -- \\
Aloe & 71.57 & 52.35 & 1339 & 25.63 & 8.50 \\
CURE-Med & 66.92 & 50.91 & 1370 & 21.35 & \textbf{4.22} \\
HuatuoGPT-o1 & \gc\textbf{71.97} & 46.62 & \gc\textbf{1648} & 33.80 & 16.67 \\
\rowcolor{gray!15} Gemma3 (4B) & 59.19 & \textbf{49.46} & 1570 & \textbf{12.97} & -- \\
MedGemma & \gc\textbf{61.62} & 31.52 & \gc\textbf{1594} & 40.14 & 27.17 \\
MedGemma1.5 & 57.33 & 32.13 & 1335 & 33.60 & \textbf{20.63} \\
\hline
\multicolumn{6}{@{}l}{\textit{Spanish}} \\
\rowcolor{gray!15} Llama3.1 (8B) & 54.69 & 41.25 & 1425 & 17.92 & -- \\
Aloe & \gc\textbf{57.73} & \gc 42.45 & \gc 1484 & 20.38 & 2.46 \\
Marmoka-en & 53.73 & \gc\textbf{43.13} & \gc 1490 & \gc\textbf{14.14} & \gc\textbf{-3.78} \\
Marmoka-es & \gc 55.15 & \gc 42.17 & \gc\textbf{1599} & \gc 17.31 & \gc -0.61 \\
\hline
\multicolumn{6}{@{}l}{\textit{Basque}} \\
\rowcolor{gray!15} Llama3.1 (8B) & 38.38 & 29.40 & 1351 & 11.97 & -- \\
Aloe & \gc 41.38 & \gc 31.48 & \gc 1507 & 13.20 & 1.23 \\
Latxa & \gc\textbf{51.57} & \gc\textbf{41.64} & \gc\textbf{1730} & 13.25 & 1.28 \\
Marmoka-en & 37.54 & \gc 30.06 & \gc 1393 & \gc 9.97 & \gc -2.00 \\
Marmoka-es & 35.88 & \gc 29.71 & \gc 1516 & \gc\textbf{8.23} & \gc\textbf{-3.74} \\
\bottomrule
\end{tabular}%
}
\caption{\rev{Relaxed accuracy, mean accuracy over the four MCQA settings (Avg.), Medical Arena Elo, IFgap, and CFD of existing medical models by language and backbone (gray). Green marks results better than the backbone, and bold the best per column within each group, where Elo is comparable. Per-setting results with standard deviations are in~\autoref{table:current_models_full}.}}
\label{table:current_models}
\end{table}

\paragraph{Recognition under format pressure.} 
In English, all \textit{Llama}-based models achieve high accuracy in \texttt{relax} (\autoref{table:current_models}), but differ in how much of it they lose to the format (\emph{IFgap}, Eq.~\eqref{eq:ifgap}; per-setting results in~\autoref{table:current_models_full}). \textit{HuatuoGPT-o1} and \textit{UltraMedical} drop clearly as format demand increases, whereas the backbone, \textit{Marmoka} and \textit{Aloe} maintain their accuracy in \texttt{strict} and \texttt{structure}. \texttt{transform} is substantially harder, being \textit{UltraMedical} the model with the largest $\Delta_{\texttt{transform}}$.

\begin{figure}[h]
    \centering
    \includegraphics[width=\linewidth]{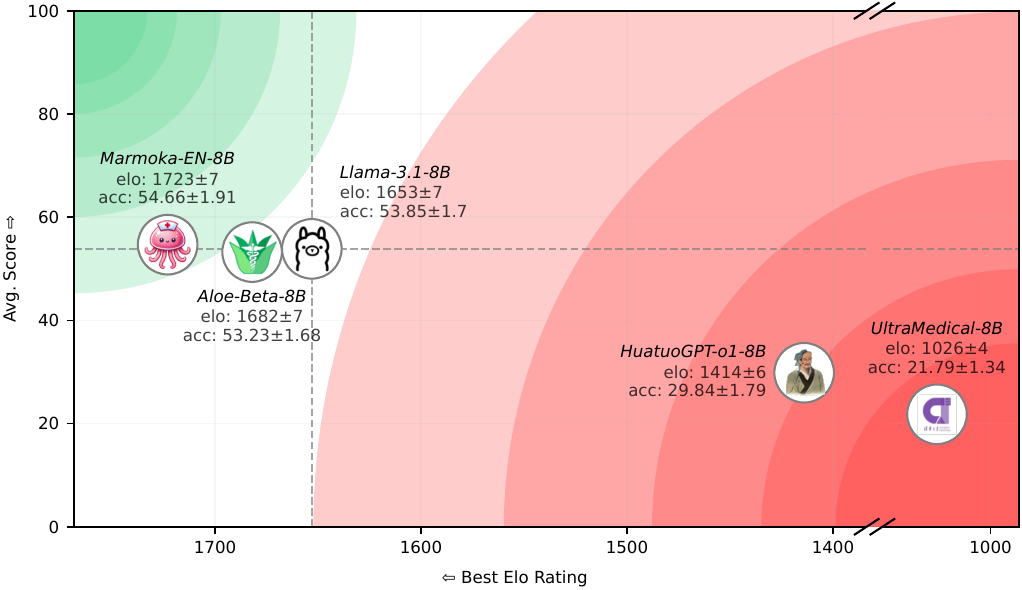}
    \caption{Med2DBench results for \textit{Llama-3.1-8B} and its medical adaptations in English, showing arena Elo (x-axis) and mean MCQA accuracy over the four settings (y-axis). Models further left and higher up perform better. Dashed lines mark the backbone; green and red areas indicate improvement and degradation.}
    \label{fig:current-models}

\end{figure}

\paragraph{Recognition and recall.} \autoref{fig:current-models} reflects these differences and adds recall, with the backbone as reference. \textit{Marmoka} and \textit{Aloe} achieve the strongest overall performance: both clearly outperform the backbone in recall and match it in recognition, indicating that their strategies better preserve IF while introducing medical knowledge. \textit{Marmoka} is also comparatively robust under the most demanding formats and in recall.

\paragraph{Other languages.} The recipe of \textit{Marmoka}, which combines CPT, general instructions, and model merging, transfers across languages: the \textit{Marmoka} models improve on their backbone in both dimensions in Spanish and Basque. Moreover, \textit{Latxa}, a general-purpose Basque model trained with the same recipe, clearly outperforms every medical model in Basque, suggesting that the recipe is effective to low-resource languages.

\paragraph{Other backbones.} With \textit{Qwen-2.5} and \textit{Gemma-3}, no medical adaptation surpasses its backbone in recognition, but they differ in recall: some preserve or even improve their Arena Elo despite losing accuracy (the format-fragile profile of \autoref{fig:med2d-plane}), whereas others decline on both dimensions.

\paragraph{Takeaways.}
Standard MCQA evaluation, represented by \texttt{relax}, thus hides substantial differences in following unfamiliar output formats and in generating the correct answer (\aref{sec:Med2DBench_graphs_discussion}). By exposing them, Med2DBench gives a more discriminative view of the trade-off between medical specialization and retained capabilities. Moreover, recognition and recall do not necessarily move together, and neither alone captures the effect of specialization. Finally, models trained on fewer than 1M instructions or 1B corpus examples consistently fail to adapt to the domain while preserving IF.

\section{Multilingual Medical Model Recipe}\label{sec:recipe}

Building on~\autoref{sec:examining}, we adopt the recipe of \citet{marmoka}
and \citet{latxa}. Moreover, we scale up the training data, since models trained at a smaller scale consistently fail to adapt to the domain while preserving IF. 
We train two multilingual medical models, with 4B and 27B parameters, as follows:

\begin{description}
    \item[Backbone.] Instruction-tuned \textit{Qwen-3.5}, the strongest
    available dense model with fewer than 70B parameters at the time of our
    experiments. Like the backbone, our models support enabling and disabling
    reasoning\footnote{Hereafter \textit{think-ON} and \textit{think-OFF},
    respectively.}.

    \item[Data.] A 6B-word corpus\footnote{2B English medical, 3B general
    Basque, and 1B Spanish medical words.} and 5M general-domain
    instructions\footnote{\url{https://huggingface.co/datasets/HuggingFaceTB/smoltalk}},
    40\% of which include reasoning traces distilled from
    \textit{Qwen-3.5-27B} (details in~\aref{app:recipe}).

    \item[Training.] CPT on these data for three epochs, validated on a
    held-out subset of the general-domain instructions to preserve IF and reasoning capabilities throughout training.

    \item[Merging.] Linear interpolation of the parameters of the CPT model
    and the backbone with equal weights,
    $\theta_m = \tfrac{1}{2}(\theta_{\mathrm{CPT}} + \theta_b)$.
\end{description}

\paragraph{Separation from Med2DBench.} 
To avoid directly inflating Med2DBench scores, the general-domain instructions exclude multiple-choice, medical, and adversarially formatted examples. Medical instruction datasets enter the training data only as raw text: each instruction and its response form a single text-completion sequence rather than an instruction-tuning example. Hyperparameters and corpus-mixture ratios are selected solely on the validation loss. This separation between model development and benchmark evaluation helps ensure a fair assessment of our models.

\section{Results}

\subsection{Our Model Compared with Its Backbone}\label{sec:vs-backbone}

\begin{figure}[H]
    \centering
    \includegraphics[width=1\linewidth]{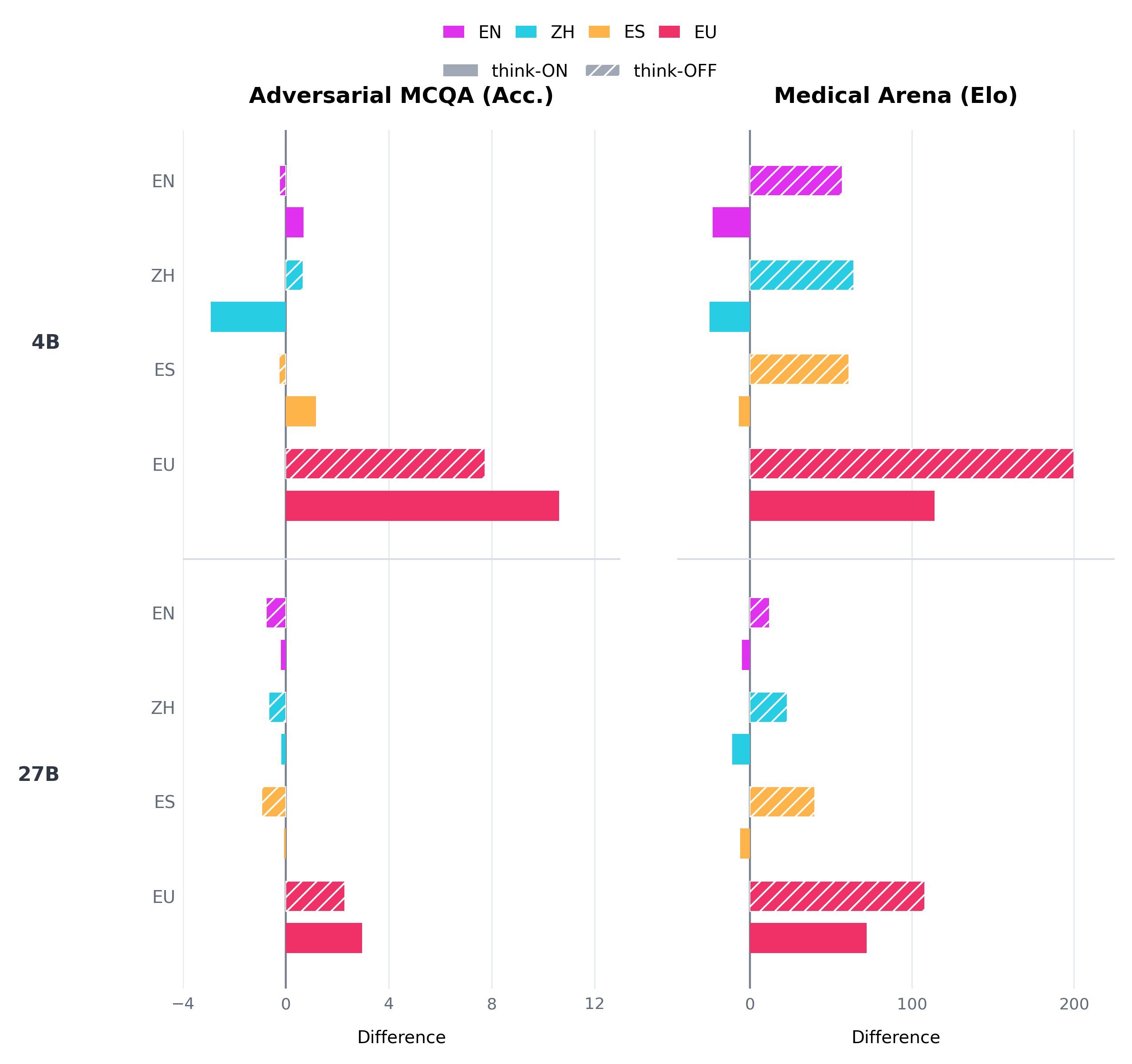}
    \caption{Comparison of our 4B and 27B models in \textit{think-ON} and \textit{think-OFF} modes with their backbone models on Adversarial MCQA (left) and Medical Arena (right), in English, Chinese, Spanish, and Basque.}
    \label{fig:horizontal_backbone}
\end{figure}

In this section, we examine the effects of our adaptation strategy by comparing the adapted models with their backbones (\autoref{fig:horizontal_backbone}). We focus on two questions: whether adaptation improves performance in Basque and whether these gains come at the expense of performance in English, Spanish, and Chinese. We analyze these effects at two model sizes (4B and 27B) and in both \textit{think-ON} and \textit{think-OFF} modes.

The clearest pattern is the consistent improvement in Basque: every adapted model outperforms its backbone in both average MCQA accuracy and Medical Arena Elo. These gains occur in both \textit{think-ON} and \textit{think-OFF} mode and at both model sizes, showing that the benefits extend across configurations and evaluation dimensions. The improvements are largest for the 4B model, although the adapted 27B model retains higher absolute MCQA accuracy.

Performance in English, Spanish, and Chinese remains broadly comparable to that of the backbones. The adapted models perform slightly better in some settings and slightly worse in others, with generally small differences. These results suggest that the improvements in Basque do not come at the cost of substantial performance losses across the other evaluated languages.

\subsection{Comparing Our Model with State-of-the-Art Models}

\begin{figure*}[t]
    \centering
    \includegraphics[width=0.9\textwidth]{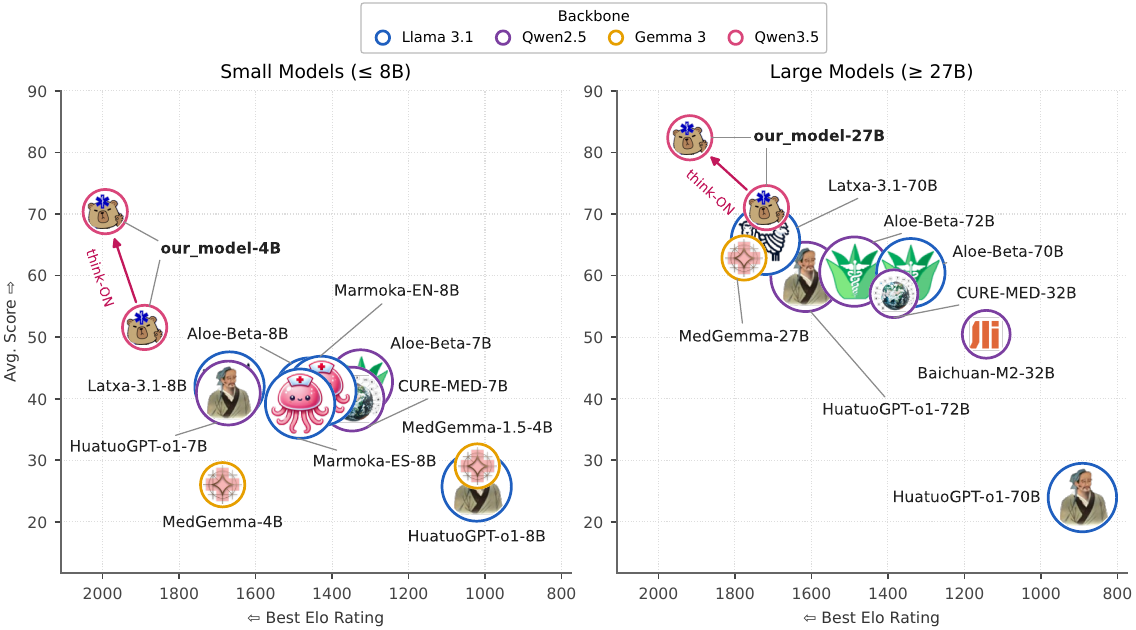}
    \caption{Comparison of our model with state-of-the-art medical models on Med2DBench, grouped into small (left) and large (right) models. Our model is evaluated in \textit{think-ON} and \textit{think-OFF} modes, with an arrow pointing from \textit{think-OFF} to \textit{think-ON} to illustrate the effect of enabling reasoning in the same model. The x-axis shows Medical Arena Elo and the y-axis shows adversarial MCQA accuracy, both averaged across the four languages (en-es-zh-eu); higher values indicate better performance. Ring colors identify each model's backbone family and model size is depicted by circle area, scaled to the number of parameters.}
    \label{fig:sota}
\end{figure*}

In this section, we compare our models with leading medical language models using Med2DBench. We organize the comparison into two size groups (see~\autoref{fig:sota}): small models ($\leq 8$B parameters) and large models ($\geq 27$B parameters).

\subsubsection{Small Models}

\autoref{fig:sota} (left) averages both dimensions over the four languages. Our model ranks first in \textit{think-ON} and \textit{think-OFF} modes, despite having fewer parameters than most competitors. \textit{think-OFF} mode reaches a mean accuracy of 51.6 and an Elo of 1890, about 9 and 200 points above the best competitors (\textit{Qwen-2.5}-based \textit{Aloe} and \textit{MedGemma}, respectively); while \textit{think-ON} mode reaches 70.4 and 1993. The other models show why both dimensions are needed: seven of them have a similar accuracy (39--43), but Elo ranges from 1325 to 1671.

The per-language results (\aref{app:sota-completo-small}) follow the same pattern. In \textit{think-ON} mode, our model obtains the highest accuracy in every setting and language, and the highest Elo everywhere except in Basque, where \textit{Latxa} leads the arena probably due to the non-medical benchmarks included for Basque. Among medical models, ours leads in Basque by a wide margin. \textit{think-OFF} mode also trails \textit{Latxa} in Basque, by a small margin in accuracy (41.0 vs.\ 41.6), and \textit{Qwen-2.5}-based \textit{HuatuoGPT-o1} in Chinese Elo (1909 vs.\ 1929).

Our \textit{think-ON} model achieves the smallest IFgap across all languages, demonstrating greater robustness to Med2DBench’s adversarial output requirements (\aref{app:sota-small}). Its generally low or negative CFD values, also observed in \textit{Llama}-based \textit{Marmoka} models, suggest that the shared adaptation strategy helps preserve IF capabilities across backbone families. \textit{Marmoka}’s lower CFD values may partly stem from larger initial IF gaps, which leave more room for relative improvement, particularly compared with \textit{Qwen-3.5} in \textit{think-ON} mode (8.24–10.39 vs. 11.97–22.06).

\subsubsection{Large Models}

The large-model results (\autoref{fig:sota}, right) broadly follow the pattern observed for small models: our 27B model in \textit{think-ON} mode leads both evaluation dimensions, reaching a mean MCQA accuracy of 82.4 and an Elo of 1918, ahead of competitors with up to 72B parameters. Unlike in the small-model comparison, \textit{think-OFF} mode leads only in MCQA accuracy (71.0), while its Elo (1718) falls below \textit{MedGemma} (1776). Enabling thinking improves both dimensions substantially, adding 11.4 percentage points in accuracy and about 200 Elo points. The per-language and instruction-following results largely mirror the small-model findings and are detailed in~\aref{app:large_results} and~\aref{app:large_ifgap}.

\section{Discussion}\label{sec:discussion}

Med2DBench reveals differences that relaxed medical MCQA conceals. Most adapted models score similarly to their backbones in the relaxed setting, yet diverge when the answer format changes or they must generate an answer without seeing the correct option. \textit{HuatuoGPT-o1}, for example, nearly matches \textit{Llama-3.1-8b} in relaxed accuracy but falls behind in the adversarial settings and Medical Arena (\autoref{fig:current-models}). Moreover, IFgap and CFD make losses in IF more visible.

Models trained extensively on MCQA instructions or with RL show the largest degradations, whereas those adapted through CPT, general instructions, and model merging tend to preserve their capabilities better (\autoref{sec:examining}). Our results are consistent with this pattern: the adapted models improve on their backbones in Basque at both sizes and in both reasoning modes, while generally remaining close to them in English, Spanish, and Chinese (\autoref{fig:horizontal_backbone}). The gains are larger at 4B, possibly because the 27B backbone starts from a higher level of Basque performance, although the adapted 27B model retains higher absolute accuracy. Chinese MCQA accuracy is an exception to the broader pattern for the 4B model in \textit{think-ON} mode. Limited Chinese training material may contribute to this drop, but its cause remains uncertain. Among large medical models, our 27B model leads both evaluation dimensions in \textit{think-ON} mode and MCQA accuracy in \textit{think-OFF} mode (\autoref{fig:sota}).

These findings suggest that learning from medical text while retaining general instruction training may preserve capabilities better than extensive training on medical MCQA instructions. They also show the value of evaluating across languages, output constraints, and independent answer generation: consistent performance across these settings provides stronger evidence of usable medical knowledge than accuracy on familiar multiple-choice formats alone. Because the compared models differ in training data, scale, and languages, we interpret the relationship between adaptation strategy and retained capabilities as a tendency rather than a causal finding.

\section{Conclusions}

We introduced Med2DBench, a two-dimensional framework that evaluates medical LLMs beyond standard MCQA. It combines adversarial MCQA, which measures recognition under increasing format demands, with a Medical Arena that measures answer generation, and it adds two metrics, IFgap and CFD, to quantify the instruction-following loss caused by adaptation. Applying it to existing models showed that relaxed MCQA accuracy hides large differences in format robustness and in generation, and that models trained extensively on MCQA instructions or with RL degrade the most, whereas those adapted through CPT, general instructions, and model merging better preserve their capabilities. 

Following this principle, we developed a family of multilingual medical LLMs (4B and 27B) based on \textit{Qwen-3.5}. Compared with their backbones, they improve substantially in Basque while remaining close in English, Spanish, and Chinese, and they achieve the smallest IFgap among the evaluated models. 
In the \textit{think-ON} mode, they also lead among medical models of their size in both dimensions, outperforming larger alternatives and demonstrating that reasoning capabilities are kept.
Future work includes controlled comparisons of adaptation strategies, extending the framework to more low-resource languages, and open-ended clinical tasks.

\section*{Limitations}

Med2DBench is built on exam-style MCQA datasets, so it measures medical knowledge and format robustness rather than performance in real clinical use. It does not assess factuality, safety, or long-form clinical tasks.

The attribution of format losses to instruction following (\texttt{strict}) and in-context learning (\texttt{structure} and \texttt{transform}) is approximate, since the last two settings also shuffle the options and add a ``none of the above'' option, which may change question difficulty. 

The existing models differ in training data, scale, languages, and backbone, so our conclusion that CPT with general instructions and model merging preserve capabilities better than MCQA-heavy SFT and RL is a tendency, not a causal finding. We did not run controlled ablations of the individual recipe components and our recipe also scales up the training data relative to prior work, so its gains cannot be attributed to the strategy alone. Moreover, we tested only one backbone family (\textit{Qwen-3.5}) and one recipe.

The training corpus includes the training splits of MedMCQA, MedQA, CasiMedicos, and PubMedQA, converted to raw text. We evaluate on these benchmarks' test data and exclude MCQA and adversarially formatted instructions, but we cannot rule out that familiarity with the source distributions inflates some scores.

\section*{Acknowledgments}
This work has been supported by the Spanish Ministry of Science, Innovation and Universities (MICIU/AEI/10.13039/501100011033) through the projects TRUST-MED (PID2025-174880OB-I00) and EDHER-MED EDHIA (PID2022-136522OB-C22), the latter co-funded by the European Union through the European Regional Development Fund (ERDF/EU); and by the Basque Government through the funding for the HiTZ AI\textless{}4Science: Artificial Intelligence and Language Technology for Science (IT2165-26) and HiTZ-AI: Artificial Intelligence and Language Technology (IT2004-26) research groups, both at the HiTZ Center (Basque Center for Language Technology).

A. Barrena has also been partially supported by the Basque Government through the ELKARTEK 2026 program for the SARETU project (KK-2026/00094) and the GAITU Plan's itsasargi-project IKER-GAITU (Project Number 32), and has been co-funded by the European Union through the ERDF via the Interreg VI-A Spain--France--Andorra program (POCTEFA) for the LINGUATEC-IA project (EFA 104/1).

A. Sánchez-Freire (PIF25/58) and M. Idoyaga (PIF24/223) have been funded by predoctoral research grants from the University of the Basque Country (EHU).

Through its Predoctoral Training Program for Non-PhD Research Personnel, the Basque Government has funded A. G. Domingo-Aldama (PRE\_2026\_2\_0178) and M. Urruela (PRE\_2026\_2\_0156).

I. De la Iglesia has been funded by the FPU grant of the Spanish Ministry of Science, Innovation and Universities (MICIU) (FPU23/03347).

This work has also been supported by the European High Performance Computing Joint Undertaking (EuroHPC JU) under grant agreement No.\ EHPC-AIF-2026SC01-156. We gratefully acknowledge the CINECA Consortium for providing access to the Leonardo supercomputing resources.

\bibliography{custom}

@article{ultramedical,
  title={Ultramedical: Building specialized generalists in biomedicine},
  author={Zhang, Kaiyan and Zeng, Sihang and Hua, Ermo and Ding, Ning and Chen, Zhang-Ren and Ma, Zhiyuan and Li, Haoxin and Cui, Ganqu and Qi, Biqing and Zhu, Xuekai and others},
  journal={Advances in Neural Information Processing Systems},
  volume={37},
  pages={26045--26081},
  year={2024}
}

@inproceedings{huatuo,
  title={Towards medical complex reasoning with LLMs through medical verifiable problems},
  author={Chen, Junying and Cai, Zhenyang and Ji, Ke and Wang, Xidong and Liu, Wanlong and Wang, Rongsheng and Wang, Benyou},
  booktitle={Findings of the Association for Computational Linguistics: ACL 2025},
  pages={14552--14573},
  year={2025}
}

@inproceedings{curemed,
  title={Cure-med: Curriculum-informed reinforcement learning for multilingual medical reasoning},
  author={Onyame, Eric and Ghosh, Akash and Baidya, Subhadip and Saha, Sriparna and Chen, Xiuying and Agarwal, Chirag},
  booktitle={Proceedings of the 64th Annual Meeting of the Association for Computational Linguistics (Volume 1: Long Papers)},
  pages={30682--30703},
  year={2026}
}

@article{medgemma,
  title={Medgemma technical report},
  author={Sellergren, Andrew and Kazemzadeh, Sahar and Jaroensri, Tiam and Kiraly, Atilla and Traverse, Madeleine and Kohlberger, Timo and Xu, Shawn and Jamil, Fayaz and Hughes, C{\'\i}an and Lau, Charles and others},
  journal={arXiv preprint arXiv:2507.05201},
  year={2025}
}

@article{medgemma15,
  title={Medgemma 1.5 technical report},
  author={Sellergren, Andrew and Gao, Chufan and Mahvar, Fereshteh and Kohlberger, Timo and Jamil, Fayaz and Traverse, Madeleine and Tono, Alberto and Sadjad, Bashir and Yang, Lin and Lau, Charles and others},
  journal={arXiv preprint arXiv:2604.05081},
  year={2026}
}

@inproceedings{latxa,
  title={Instructing Large Language Models for Low-Resource Languages: A Systematic Study for Basque},
  author={Sainz, Oscar and Perez, Naiara and Etxaniz, Julen and de Landa, Joseba Fernandez and Aldabe, Itziar and Garc{\'\i}a-Ferrero, Iker and Zabala, Aimar and Azurmendi, Ekhi and Rigau, German and Agirre, Eneko and others},
  booktitle={Proceedings of the 2025 Conference on Empirical Methods in Natural Language Processing},
  pages={29124--29148},
  year={2025}
}

@article{aloe,
  title={{The Aloe Family Recipe for Open and Specialized Healthcare LLMs}},
  author={Garcia-Gasulla, Dario and Bayarri-Planas, Jordi and Gururajan, Ashwin Kumar and Lopez-Cuena, Enrique and Tormos, Adrian and Hinjos, Daniel and Bernabeu-Perez, Pablo and Arias-Duart, Anna and Martin-Torres, Pablo Agustin and Gonzalez-Mallo, Marta and others},
  journal={npj Digital Medicine},
  year={2026},
  publisher={Nature Publishing Group UK London}
}

@article{marmoka,
  title={To Adapt or not to Adapt, Rethinking the Value of Medical Knowledge-Aware Large Language Models},
  author={Domingo-Aldama, Ane G and De La Iglesia, Iker and Urruela, Maitane and Atutxa, Aitziber and Barrena, Ander},
  journal={arXiv preprint arXiv:2604.06854},
  year={2026}
}

@misc{qwen3.5,
    title  = {{Qwen3.5}: Towards Native Multimodal Agents},
    author = {{Qwen Team}},
    month  = {February},
    year   = {2026},
    url    = {https://qwen.ai/blog?id=qwen3.5}
}

@article{baichuan-m2,
  author       = {Chengfeng Dou and
                  Chong Liu and
                  Fan Yang and
                  Fei Li and
                  Jiyuan Jia and
                  Mingyang Chen and
                  Qiang Ju and
                  Shuai Wang and
                  Shunya Dang and
                  Tianpeng Li and
                  Xiangrong Zeng and
                  Yijie Zhou and
                  Chenzheng Zhu and
                  Da Pan and
                  Fei Deng and
                  Guangwei Ai and
                  Guosheng Dong and
                  Hongda Zhang and
                  Jinyang Tai and
                  Jixiang Hong and
                  Kai Lu and
                  Linzhuang Sun and
                  Peidong Guo and
                  Qian Ma and
                  Rihui Xin and
                  Shihui Yang and
                  Shusen Zhang and
                  Yichuan Mo and
                  Zheng Liang and
                  Zhishou Zhang and
                  Hengfu Cui and
                  Zuyi Zhu and
                  Xiaochuan Wang},
  title        = {Baichuan-M2: Scaling Medical Capability with Large Verifier System},
  journal      = {CoRR},
  volume       = {abs/2509.02208},
  year         = {2025},
  url          = {https://doi.org/10.48550/arXiv.2509.02208},
  doi          = {10.48550/ARXIV.2509.02208},
  eprinttype   = {arXiv},
  eprint       = {2509.02208},
  bibsource    = {dblp computer science bibliography, https://dblp.org}
}

@inproceedings{langmixrlm,
  title={Language mixing in reasoning language models: Patterns, impact, and internal causes},
  author={Wang, Mingyang and Lange, Lukas and Adel, Heike and Ma, Yunpu and Str{\"o}tgen, Jannik and Sch{\"u}tze, Hinrich},
  booktitle={Proceedings of the 2025 Conference on Empirical Methods in Natural Language Processing},
  pages={2637--2665},
  year={2025}
}

@inproceedings{langmixbilingual,
  title={The impact of language mixing on bilingual llm reasoning},
  author={Li, Yihao and Xin, Jiayi and Miao, Miranda Muqing and Long, Qi and Ungar, Lyle},
  booktitle={Proceedings of the 2025 Conference on Empirical Methods in Natural Language Processing},
  pages={32519--32536},
  year={2025}
}

@inproceedings{reasonmed,
  title={Reasonmed: A 370k multi-agent generated dataset for advancing medical reasoning},
  author={Sun, Yu and Qian, Xingyu and Xu, Weiwen and Zhang, Hao and Xiao, Chenghao and Li, Long and Zhao, Deli and Huang, Wenbing and Xu, Tingyang and Bai, Qifeng and others},
  booktitle={Proceedings of the 2025 Conference on Empirical Methods in Natural Language Processing},
  pages={26457--26478},
  year={2025}
}

@inproceedings{app,
  title={Ask patients with patience: Enabling llms for human-centric medical dialogue with grounded reasoning},
  author={Zhu, Jiayuan and Pan, Jiazhen and Liu, Yuyuan and Liu, Fenglin and Wu, Junde},
  booktitle={Proceedings of the 2025 Conference on Empirical Methods in Natural Language Processing},
  pages={2846--2857},
  year={2025}
}

@inproceedings{thinkslm,
  title={Thinkslm: Towards reasoning in small language models},
  author={Srivastava, Gaurav and Cao, Shuxiang and Wang, Xuan},
  booktitle={Proceedings of the 2025 Conference on Empirical Methods in Natural Language Processing},
  pages={32600--32650},
  year={2025}
}

@inproceedings{superficial,
  title={Superficial self-improved reasoners benefit from model merging},
  author={Yuan, Xiangchi and Zhang, Chunhui and Liu, Zheyuan and Shi, Dachuan and Pan, Leyan and Vosoughi, Soroush and Lee, Wenke},
  booktitle={Proceedings of the 2025 Conference on Empirical Methods in Natural Language Processing},
  pages={5912--5932},
  year={2025}
}

@inproceedings{tracing,
  title={Tracing Multilingual Knowledge Acquisition Dynamics in Domain Adaptation: A Case Study of Biomedical Adaptation},
  author={Zhao, Xin and Yoshinaga, Naoki and Tsuta, Yuma and Aizawa, Akiko},
  booktitle={Proceedings of the 19th Conference of the European Chapter of the Association for Computational Linguistics (Volume 1: Long Papers)},
  pages={5739--5760},
  year={2026}
}

@inproceedings{remedqa,
  title={ReMedQA: Are We Done With Medical Multiple-Choice Benchmarks?},
  author={Cocchieri, Alessio and Ragazzi, Luca and Tagliavini, Giuseppe and Moro, Gianluca},
  booktitle={Proceedings of the 19th Conference of the European Chapter of the Association for Computational Linguistics (Volume 1: Long Papers)},
  pages={2706--2738},
  year={2026}
}

@inproceedings{reasoningknowledge,
  title={Reasoning or Knowledge: Stratified Evaluation of Biomedical LLMs},
  author={Thapa, Rahul and Wu, Qingyang and Wu, Kevin and Zhang, Harrison G and Zhang, Angela and Wu, Eric and Ye, Haotian and Zou, James},
  booktitle={Proceedings of the 19th Conference of the European Chapter of the Association for Computational Linguistics (Volume 1: Long Papers)},
  pages={2450--2483},
  year={2026}
}

@inproceedings{automedeval,
  title={AutoMedEval: Harnessing language models for automatic medical capability evaluation},
  author={Zhang, Xiechi and Ouyang, Zetian and Wang, Linlin and De Melo, Gerard and Cao, Zhu and Wang, Xiaoling and Zhang, Ya and Wang, Yanfeng and He, Liang},
  booktitle={Proceedings of the 63rd Annual Meeting of the Association for Computational Linguistics (Volume 1: Long Papers)},
  pages={6272--6285},
  year={2025}
}

@inproceedings{medriskeval,
  title={Medriskeval: Medical risk evaluation benchmark of language models, on the importance of user perspectives in healthcare settings},
  author={Corbeil, Jean-Philippe and Kim, Minseon and Griot, Maxime and Agarwal, Sheela and Sordoni, Alessandro and Beaulieu, Fran{\c{c}}ois and Vozila, Paul},
  booktitle={Proceedings of the 19th Conference of the European Chapter of the Association for Computational Linguistics (Volume 5: Industry Track)},
  pages={513--524},
  year={2026}
}

@inproceedings{devise,
  title={DeVisE: Towards the Behavioral Testing of Medical Large Language Models},
  author={Tagliabue, Camila Zurdo and Boll, Heloisa Oss and Erdem, Aykut and Erdem, Erkut and Calixto, Iacer},
  booktitle={Findings of the Association for Computational Linguistics: EACL 2026},
  pages={6427--6441},
  year={2026}
}

@article{paloma,
  title={Advancing Spanish clinical language understanding through domain-adaptive pretraining and new open clinical resources},
  author={Subies, Guillem Garc{\'\i}a and Jim{\'e}nez, {\'A}lvaro Barbero and Fern{\'a}ndez, Paloma Mart{\'\i}nez},
  journal={Engineering Applications of Artificial Intelligence},
  volume={178},
  pages={114998},
  year={2026},
  publisher={Elsevier}
}

@inproceedings{griot2025pattern,
  title={Pattern recognition or medical knowledge? The problem with multiple-choice questions in medicine},
  author={Griot, Maxime and Vanderdonckt, Jean and Yuksel, Demet and Hemptinne, Coralie},
  booktitle={Proceedings of the 63rd Annual Meeting of the Association for Computational Linguistics (Volume 1: Long Papers)},
  pages={5321--5341},
  year={2025}
}

@inproceedings{jeong2024medical,
  title={Medical adaptation of large language and vision-language models: Are we making progress?},
  author={Jeong, Daniel P and Garg, Saurabh and Lipton, Zachary Chase and Oberst, Michael},
  booktitle={Proceedings of the 2024 Conference on Empirical Methods in Natural Language Processing},
  pages={12143--12170},
  year={2024}
}

@inproceedings{chiang2024chatbot,
  author       = {Wei{-}Lin Chiang and
                  Lianmin Zheng and
                  Ying Sheng and
                  Anastasios Nikolas Angelopoulos and
                  Tianle Li and
                  Dacheng Li and
                  Banghua Zhu and
                  Hao Zhang and
                  Michael I. Jordan and
                  Joseph E. Gonzalez and
                  Ion Stoica},
  editor       = {Ruslan Salakhutdinov and
                  Zico Kolter and
                  Katherine A. Heller and
                  Adrian Weller and
                  Nuria Oliver and
                  Jonathan Scarlett and
                  Felix Berkenkamp},
  title        = {{Chatbot Arena: An Open Platform for Evaluating LLMs by Human Preference}},
  booktitle    = {Forty-first International Conference on Machine Learning, {ICML} 2024,
                  Vienna, Austria, July 21-27, 2024},
  series       = {Proceedings of Machine Learning Research},
  volume       = {235},
  pages        = {8359--8388},
  year         = {2024},
  url          = {https://proceedings.mlr.press/v235/chiang24b.html},
  bibsource    = {dblp computer science bibliography, https://dblp.org}
}

@article{de2025eriberta,
  title={EriBERTa Private Surpasses her Public Alter Ego: Enhancing a Bilingual Pretrained Encoder with Limited Private Medical Data},
  author={De la Iglesia, Iker and S{\'a}nchez-Freire, Adri{\'a}n and Urquijo-Dur{\'a}n, Oier and Barrena, Ander and Atutxa, Aitziber},
  journal={Procesamiento del Lenguaje Natural},
  volume={75},
  pages={283--296},
  year={2025}
}

@article{mmlu,
      title={Measuring Massive Multitask Language Understanding},
      author={Dan Hendrycks and Collin Burns and Steven Basart and Andy Zou and Mantas Mazeika and Dawn Song and Jacob Steinhardt},
      journal={Proceedings of the International Conference on Learning Representations (ICLR)},
      year={2021}
    }

@article{medqa,
  title={What disease does this patient have? a large-scale open domain question answering dataset from medical exams},
  author={Jin, Di and Pan, Eileen and Oufattole, Nassim and Weng, Wei-Hung and Fang, Hanyi and Szolovits, Peter},
  journal={Applied Sciences},
  volume={11},
  number={14},
  pages={6421},
  year={2021},
  publisher={MDPI}
}

@InProceedings{medmcqa,
  title={MedMCQA: A Large-scale Multi-Subject Multi-Choice Dataset for Medical domain Question Answering},
  author={Pal, Ankit and Umapathi, Logesh Kumar and Sankarasubbu, Malaikannan},
  booktitle={Proceedings of the Conference on Health, Inference, and Learning},
  pages={248--260},
  year={2022},
  editor={Flores, Gerardo and Chen, George H and Pollard, Tom and Ho, Joyce C and Naumann, Tristan},
  volume={174},
  series={Proceedings of Machine Learning Research},
  month={07--08 Apr},
  publisher={PMLR},
  url={https://proceedings.mlr.press/v174/pal22a.html}
}

@article{casimedicos,
  author       = {Iakes Goenaga and
                  Aitziber Atutxa and
                  Koldo Gojenola and
                  Maite Oronoz and
                  Rodrigo Agerri},
  title        = {Explanatory argument extraction of correct answers in resident medical
                  exams},
  journal      = {Artif. Intell. Medicine},
  volume       = {157},
  pages        = {102985},
  year         = {2024},
  url          = {https://doi.org/10.1016/j.artmed.2024.102985},
  doi          = {10.1016/J.ARTMED.2024.102985},
  bibsource    = {dblp computer science bibliography, https://dblp.org}
}

@inproceedings{careqa,
    title = "Automatic Evaluation of Healthcare {LLM}s Beyond Question-Answering",
    author = "Arias-Duart, Anna  and
      Martin-Torres, Pablo Agustin  and
      Hinjos, Daniel  and
      Bernabeu-Perez, Pablo  and
      Ganzabal, Lucia Urcelay  and
      Mallo, Marta Gonzalez  and
      Gururajan, Ashwin Kumar  and
      Lopez-Cuena, Enrique  and
      Alvarez-Napagao, Sergio  and
      Garcia-Gasulla, Dario",
    editor = "Chiruzzo, Luis  and
      Ritter, Alan  and
      Wang, Lu",
    booktitle = "Proceedings of the 2025 Conference of the Nations of the Americas Chapter of the Association for Computational Linguistics: Human Language Technologies (Volume 2: Short Papers)",
    month = apr,
    year = "2025",
    address = "Albuquerque, New Mexico",
    publisher = "Association for Computational Linguistics",
    url = "https://aclanthology.org/2025.naacl-short.10/",
    pages = "108--130",
    ISBN = "979-8-89176-190-2",
}

@misc{etxaniz2024bertaqa,
      title={BertaQA: How Much Do Language Models Know About Local Culture?}, 
      author={Julen Etxaniz and Gorka Azkune and Aitor Soroa and Oier Lopez de Lacalle and Mikel Artetxe},
      year={2024},
      eprint={2406.07302},
      archivePrefix={arXiv},
      primaryClass={cs.CL}
}

@inproceedings{etxaniz2024latxa,
    title = "Latxa: An Open Language Model and Evaluation Suite for {B}asque",
    author = "Etxaniz, Julen  and
      Sainz, Oscar  and
      Perez, Naiara  and
      Aldabe, Itziar  and
      Rigau, German  and
      Agirre, Eneko  and
      Ormazabal, Aitor  and
      Artetxe, Mikel  and
      Soroa, Aitor",
    editor = "Ku, Lun-Wei  and
      Martins, Andre  and
      Srikumar, Vivek",
    booktitle = "Proceedings of the 62nd Annual Meeting of the {A}ssociation for {C}omputational {L}inguistics (Volume 1: Long Papers)",
    month = aug,
    year = "2024",
    address = "Bangkok, Thailand",
    publisher = "Association for Computational Linguistics",
    url = "https://aclanthology.org/2024.acl-long.799/",
    doi = "10.18653/v1/2024.acl-long.799",
    pages = "14952--14972",
}

@inproceedings{wicked,
  title     = {{W}i{C}ke{D}: A Simple Method to Make Multiple Choice Benchmarks More Challenging},
  author    = {Elhady, Ahmed and Agirre, Eneko and Artetxe, Mikel},
  booktitle = {Proceedings of the 63rd Annual Meeting of the Association for Computational Linguistics (Volume 2: Short Papers)},
  year      = {2025},
  month     = jul,
  address   = {Vienna, Austria},
  publisher = {Association for Computational Linguistics},
  pages     = {1183--1192},
  doi       = {10.18653/v1/2025.acl-short.94}
}

@article{fleiss1971measuring,
  author  = {Fleiss, Joseph L.},
  title   = {Measuring Nominal Scale Agreement among Many Raters},
  journal = {Psychological Bulletin},
  year    = {1971},
  volume  = {76},
  number  = {5},
  pages   = {378--382},
  doi     = {10.1037/h0031619}
}

@article{cohen1960coefficient,
  author  = {Cohen, Jacob},
  title   = {A Coefficient of Agreement for Nominal Scales},
  journal = {Educational and Psychological Measurement},
  year    = {1960},
  volume  = {20},
  number  = {1},
  pages   = {37--46},
  doi     = {10.1177/001316446002000104}
}

@article{zhou2023instructionfollowing,
  title   = {Instruction-Following Evaluation for Large Language Models},
  author  = {Zhou, Jeffrey and Lu, Tianjian and Mishra, Swaroop and Brahma, Siddhartha and Basu, Sujoy and Luan, Yi and Zhou, Denny and Hou, Le},
  journal = {arXiv preprint arXiv:2311.07911},
  year    = {2023},
  eprint  = {2311.07911},
  archivePrefix = {arXiv},
  primaryClass  = {cs.CL}
}

@software{rapidfuzz,
  author       = {Max Bachmann},
  title        = {rapidfuzz/RapidFuzz: Release 3.13.0},
  month        = apr,
  year         = 2025,
  publisher    = {Zenodo},
  version      = {v3.13.0},
  doi          = {10.5281/zenodo.15133267},
  url          = {https://doi.org/10.5281/zenodo.15133267},
}

@book{elo1978rating,
  author    = {Elo, Arpad E.},
  title     = {The Rating of Chessplayers, Past and Present},
  year      = {1978},
  publisher = {Arco Publishing},
  address   = {New York}
}

@inproceedings{ponce2026judging,
  title={Judging Instruction Responses in a Low-Resource Language: A Case Study on Basque},
  author={Ponce, David and Gete, Harritxu and Etchegoyhen, Thierry and Zubiaga, Irune and Soroa, Aitor},
  booktitle={Proceedings of the Fifteenth Language Resources and Evaluation Conference (LREC 2026)},
  volume={11},
  number={16},
  pages={281--298},
  year={2026}
}

@article{spearman1904proof,
  author  = {Spearman, Charles},
  title   = {The Proof and Measurement of Association between Two Things},
  journal = {The American Journal of Psychology},
  volume  = {15},
  number  = {1},
  pages   = {72--101},
  year    = {1904},
  doi     = {10.2307/1412159}
}

@article{kendall1938new,
  author  = {Kendall, Maurice G.},
  title   = {A New Measure of Rank Correlation},
  journal = {Biometrika},
  volume  = {30},
  number  = {1/2},
  pages   = {81--93},
  year    = {1938},
  doi     = {10.1093/biomet/30.1-2.81}
}

@inproceedings{doll-etal-2026-continual,
    title = {"Can Continual Pretraining Bridge the Performance Gap between General-purpose and Specialized Language Models in the Medical Domain?"},
    author = "Doll, Niclas  and
      Buschhoff, Jasper Schulze  and
      Satheesh, Shalaka  and
      Abdelwahab, Hammam  and
      Allende-Cid, H{\'e}ctor  and
      Klug, Katrin",
    editor = "Liakata, Maria  and
      Moreira, Viviane P.  and
      Zhang, Jiajun  and
      Jurgens, David",
    booktitle = "Proceedings of the 64th Annual Meeting of the {A}ssociation for {C}omputational {L}inguistics (Volume 1: Long Papers)",
    month = jul,
    year = "2026",
    address = "San Diego, California, United States",
    publisher = "Association for Computational Linguistics",
    url = "https://aclanthology.org/2026.acl-long.17/",
    doi = "10.18653/v1/2026.acl-long.17",
    pages = "427--444",
    ISBN = "979-8-89176-390-6",
}
\onecolumn
\appendix

\section{Medical Datasets Used on the Evaluation Framework}
\label{sec:anex_datasets_bench}
\autoref{tab:datasets} provides an overview of the datasets used in the adversarial multiple-choice evaluation and the generative arena. For each dataset, we report the language, number of evaluation instances, number of answer options in the original questions, and a brief description with the corresponding reference. The benchmark includes medical tasks in English, Chinese, Spanish, and Basque, complemented by general capability assessments in Basque. To reduce computational costs, we evaluated a random sample of up to 512 instances from each dataset across five runs and report the mean and standard deviation for each metric. For \textit{med\_exams}, we evaluated a random sample of up to 3,000 instances, with a maximum of 512 instances per exam type when available. An additional experiment using the complete dataset yielded comparable results, confirming that sampling 512 instances substantially reduces computational cost without materially affecting performance estimates.
\begin{table*}[htb!]
\centering
\begin{adjustbox}{max width=\linewidth}
\begin{tabularx}{1.5\textwidth}{lp{0.2\linewidth}ccX}
\toprule
\textbf{Language} &
\textbf{Dataset} &
\textbf{\# Instances} &
\textbf{\# Options} &
\textbf{Description} \\
\midrule

\multirow[t]{4}{*}{\textit{EN}}
 & Casimedicos-exp (en) \par \citep{casimedicos}
 & 125 & 4-5
 & Clinical cases from MIR medical residency exams, with multiple-choice answers and explanations written by physicians. English translation. \\

 & MedMCQA \par \citep{medmcqa}
 & 4.18k & 4 
 & Multiple-choice questions from India's AIIMS and NEET PG medical entrance exams. Covers 21 subjects and includes answer explanations. \\

& MedQA \par \citep{medqa}
 & 1.27k & 4 
 & A multiple-choice adaptation for solving medical problems collected from professional
medical board exams. \\

 & CareQA (en) \par \citep{careqa}
 & 5.62k & 4
 & Questions from Spain's specialized healthcare training (FSE) exams (2020--2024), covering six healthcare disciplines. English version translated using GPT-4. \\

 & MMLU (en) \par \citep{mmlu}
 & 1.08k & 4
 & Multiple-choice benchmark covering a broad range of subjects. We selected the subsets relevant to medicine: virology, high school psychology, professional psychology, college medicine, anatomy, clinical knowledge, college biology and medical genetics. Original English version. \\

\cdashline{1-5}

\multirow[t]{2}{*}{\textit{ZH}}
 & MedQA (zh) \par \citep{medqa}
 & 4.84k & 4
 & Multiple-choice questions from medical licensing exams. MedQA includes Chinese-language data from mainland China and Taiwan. \\

 & MMMLU (zh) \par
   \href{https://huggingface.co/datasets/openai/MMMLU}{Dataset reference}
 & 1.08k & 4
 & Carefully translated multilingual version of the MMLU test set, produced by professional human translators. We selected the subsets relevant to medicine: virology, high school psychology, professional psychology, professional medicine, college medicine, anatomy, clinical knowledge, college biology and medical genetics. Chinese version. \\

\cdashline{1-5}

\multirow[t]{4}{*}{\textit{ES}}
 & Casimedicos-exp (es) \par \citep{casimedicos}
 & 125 & 4-5
 & Clinical cases from MIR medical residency exams, with multiple-choice answers and explanations written by physicians. Spanish version. \\

 & CareQA (es) \par \citep{careqa}
 & 5.62k & 4
 & Questions from Spain's specialized healthcare training (FSE) exams (2020--2024), covering six healthcare disciplines. Original Spanish version. \\

 & med\_exams (es) \par \citep{etxaniz2024latxa}
 & 11.5k & 4
 & Healthcare-related subset of EusExams-v2, a collection of public service examination questions from Basque institutions. We selected exams from the Health domain. Spanish version. \\

 & MMMLU (es) \par
   \href{https://huggingface.co/datasets/openai/MMMLU}{Dataset reference}
 & 1.08k & 4
 & Carefully translated multilingual version of the MMLU test set, produced by professional human translators. We selected the subsets relevant to medicine: virology, high school psychology, professional psychology, professional medicine, college medicine, anatomy, clinical knowledge, college biology and medical genetics. Spanish version. \\

\cdashline{1-5}

\multirow[t]{4}{*}{\textit{EU}}
 & med\_exams (eu)  \par \citep{etxaniz2024latxa}
 & 6.01k & 4
 & Healthcare-related subset of EusExams-v2, a collection of public service examination questions from Basque institutions. We selected exams from the Health domain. Basque version. \\
 & BertaQA \par \citep{etxaniz2024bertaqa}
 & 4.76k & 3
 & General knowledge questions covering local Basque culture and global knowledge. A bilingual Basque--English dataset; we use the Basque version. \\
 
 & EusProficiency \par \citep{etxaniz2024latxa}
 & 5,169 & 4
 & Exercises from EGA exams (1998--2008), corresponding to C1-level Basque proficiency. Assesses language competency with four choices and one correct answer. \\

 & EusReading \par \citep{etxaniz2024latxa}
 & 352 & 4
 & Reading comprehension exercises from EGA exams (1998--2008). Four-option questions based on texts in Basque. \\
\bottomrule

\end{tabularx}
\end{adjustbox}
\caption{Summary of the datasets used to evaluate models on our benchmark.}
\label{tab:datasets}
\end{table*}

\newpage
\section{Extended Examination of Existing Medical Models' on Med2DBench}
\subsection{Adversarial MCQA Results of Existing Medical Models} \label{annex:existing_mm}
This appendix reports the complete Med2DBench results for the models discussed in the main text (\autoref{table:current_models_full}), including IFgap and CFD. English evaluations cover medical adaptations of \textit{Llama-3.1-8B}, \textit{Qwen-2.5-7B}, and \textit{Gemma-3-4B}. Spanish and Basque evaluations focus on \textit{Llama-3.1-8B} adaptations, including \textit{Marmoka-es} and the general-purpose Basque model \textit{Latxa}. Each adaptation is compared with its own backbone.

Adaptation improves some aggregate results, but the gains vary by model and language. In English, \textit{Marmoka-en} raises Llama's mean MCQA accuracy from 53.85 to 54.66 and Medical Arena Elo from 1653 to 1723; \textit{Aloe} raises Elo to 1682 but slightly lowers accuracy. In Spanish, both \textit{Marmoka} variants improve both measures: \textit{Marmoka-en} reaches the highest mean accuracy (43.13 versus 41.25), while \textit{Marmoka-es} reaches the highest Elo (1599 versus 1425 for the backbone and 1490 for \textit{Marmoka-en}). In Basque, \textit{Latxa} leads on mean accuracy (41.64 versus 29.40), Elo (1730 versus 1351), and all four MCQA settings. Because the Basque evaluation also includes general knowledge and language tasks, its advantage may partly reflect broader Basque proficiency.

None of the \textit{Qwen2.5} adaptations improves mean MCQA accuracy (46.62–52.35 versus 58.98); only \textit{HuatuoGPT-o1} matches the backbone’s Elo (1648 versus 1640). \textit{MedGemma} slightly improves on \textit{Gemma-3-4B} Elo (1594 versus 1570) while sharply reducing mean accuracy (31.52 versus 49.46), including strict accuracy (0.03 versus 58.57). \textit{MedGemma1.5} falls below the backbone on both aggregate measures.

IFgap and CFD show that aggregate gains do not guarantee robustness to output constraints. \textit{Marmoka-en} reduces IFgap relative to Llama in all three languages, and \textit{Marmoka-es} has negative CFD in Spanish and Basque. \textit{Aloe} widens the gap, as do all evaluated \textit{Qwen-2.5} and \textit{Gemma-3} adaptations. The largest CFD increases occur for English \textit{UltraMedical} ($+38.67$) and Llama-based \textit{HuatuoGPT-o1} ($+32.47$). Even \textit{Latxa}, despite leading both Basque aggregate measures, slightly widens IFgap ($+1.28$).

\begin{table*}[htb!]
\centering
\small
\setlength{\tabcolsep}{5pt}
\renewcommand{\arraystretch}{1.05}
\setlength{\aboverulesep}{0pt}
\setlength{\belowrulesep}{0pt}
\setlength{\extrarowheight}{.75ex}
\resizebox{0.92\textwidth}{!}{%
\begin{tabular}{@{}cccccc!{\vrule width \arrayrulewidth}cccc@{}}
\toprule
\textbf{Language} & \textbf{Model}
& \textbf{Relax} & \textbf{Strict}
& \textbf{Structure}
& \multicolumn{1}{c}{\textbf{Transform}}
& \multicolumn{1}{c}{\textbf{Avg.}}
& \textbf{Elo}
& \textbf{IFgap} $\downarrow$
& \textbf{CFD} $\downarrow$ \\
\hline

\multirow{12}{*}{\textbf{EN}}
& \cellcolor{gray!15}\textit{Llama-3.1-8B}
& \cellcolor{gray!15}66.55$_{\pm1.68}$
& \cellcolor{gray!15}62.50$_{\pm1.57}$
& \cellcolor{gray!15}61.44$_{\pm1.44}$
& \cellcolor{gray!15}24.91$_{\pm2.10}$
& \cellcolor{gray!15}53.85$_{\pm1.70}$
& \cellcolor{gray!15}\rev{1653}$_{\pm7}$
& \cellcolor{gray!15}16.93
& \cellcolor{gray!15}-- \\

& Aloe
& \cellcolor[HTML]{B6D7A8}\textbf{68.92}$_{\pm1.11}$
& 59.24$_{\pm1.40}$
& 55.55$_{\pm1.88}$
& \cellcolor[HTML]{B6D7A8}\textbf{29.22}$_{\pm2.33}$
& 53.23$_{\pm1.68}$
& \cellcolor[HTML]{B6D7A8}\rev{1682}$_{\pm7}$
& 20.92 & 3.99 \\

& HuatuoGPT-o1
& \cellcolor[HTML]{B6D7A8}66.89$_{\pm1.74}$
& 17.23$_{\pm1.49}$
& 13.17$_{\pm1.43}$
& 22.08$_{\pm2.51}$
& 29.84$_{\pm1.79}$
& \rev{1414}$_{\pm6}$
& 49.40 & 32.47 \\

& Marmoka-en
& 65.67$_{\pm1.43}$
& \cellcolor[HTML]{B6D7A8}\textbf{63.66}$_{\pm2.01}$
& \cellcolor[HTML]{B6D7A8}\textbf{61.62}$_{\pm1.87}$
& \cellcolor[HTML]{B6D7A8}27.69$_{\pm2.33}$
& \cellcolor[HTML]{B6D7A8}\textbf{54.66}$_{\pm1.91}$
& \cellcolor[HTML]{B6D7A8}\textbf{\rev{1723}}$_{\pm7}$
& \cellcolor[HTML]{B6D7A8}\textbf{14.68}
& \cellcolor[HTML]{B6D7A8}\textbf{-2.25} \\

& UltraMedical
& 63.49$_{\pm1.56}$ & 13.56$_{\pm1.69}$
& 1.92$_{\pm0.76}$ & 8.20$_{\pm1.34}$
& 21.79$_{\pm1.34}$ & \rev{1026}$_{\pm4}$
& 55.60 & 38.67 \\

\cdashline{2-10}

& \cellcolor{gray!15}\textit{Qwen-2.5-7B}
& \cellcolor{gray!15}71.82$_{\pm0.99}$
& \cellcolor{gray!15}\textbf{71.64}$_{\pm1.02}$
& \cellcolor{gray!15}\textbf{62.02}$_{\pm1.38}$
& \cellcolor{gray!15}\textbf{30.42}$_{\pm2.27}$
& \cellcolor{gray!15}\textbf{58.98}$_{\pm1.42}$
& \cellcolor{gray!15}1640$_{\pm7}$
& \cellcolor{gray!15}\textbf{17.13}
& \cellcolor{gray!15}-- \\

& Aloe
& 71.57$_{\pm1.37}$ & 64.62$_{\pm1.80}$
& 51.59$_{\pm1.99}$ & 21.61$_{\pm2.31}$
& 52.35$_{\pm1.87}$ & 1339$_{\pm5}$
& 25.63 & 8.50 \\

& CURE-Med
& 66.92$_{\pm1.50}$ & 61.23$_{\pm1.54}$
& 54.00$_{\pm1.56}$ & 21.49$_{\pm2.06}$
& 50.91$_{\pm1.67}$ & 1370$_{\pm6}$
& 21.35 & \textbf{4.22} \\

& HuatuoGPT-o1
& \cellcolor[HTML]{B6D7A8}\textbf{71.97}$_{\pm1.12}$
& 53.92$_{\pm2.14}$
& 31.66$_{\pm2.30}$
& 28.92$_{\pm2.28}$
& 46.62$_{\pm1.96}$
& \cellcolor[HTML]{B6D7A8}\textbf{1648}$_{\pm7}$
& 33.80 & 16.67 \\

\cdashline{2-10}

& \cellcolor{gray!15}\textit{Gemma-3-4B}
& \cellcolor{gray!15}59.19$_{\pm1.23}$
& \cellcolor{gray!15}\textbf{58.57}$_{\pm1.35}$
& \cellcolor{gray!15}53.75$_{\pm1.11}$
& \cellcolor{gray!15}\textbf{26.34}$_{\pm1.98}$
& \cellcolor{gray!15}\textbf{49.46}$_{\pm1.42}$
& \cellcolor{gray!15}1570$_{\pm7}$
& \cellcolor{gray!15}\textbf{12.97}
& \cellcolor{gray!15}-- \\

& MedGemma
& \cellcolor[HTML]{B6D7A8}\textbf{61.62}$_{\pm1.13}$
& 0.03$_{\pm0.05}$
& \cellcolor[HTML]{B6D7A8}\textbf{57.74}$_{\pm1.16}$
& 6.67$_{\pm1.37}$
& 31.52$_{\pm0.93}$
& \cellcolor[HTML]{B6D7A8}\textbf{1594}$_{\pm7}$
& 40.14 & 27.17 \\

& MedGemma1.5
& 57.33$_{\pm1.95}$ & 26.71$_{\pm2.08}$
& 28.64$_{\pm2.24}$ & 15.85$_{\pm1.89}$
& 32.13$_{\pm2.04}$ & 1335$_{\pm5}$
& 33.60 & \textbf{20.63} \\

\midrule

\multirow{4}{*}{\textbf{ES}}
& \cellcolor{gray!15}\textit{Llama-3.1-8B}
& \cellcolor{gray!15}54.69$_{\pm1.76}$
& \cellcolor{gray!15}47.71$_{\pm1.67}$
& \cellcolor{gray!15}43.28$_{\pm1.86}$
& \cellcolor{gray!15}19.33$_{\pm2.45}$
& \cellcolor{gray!15}41.25$_{\pm1.94}$
& \cellcolor{gray!15}1425$_{\pm6}$
& \cellcolor{gray!15}17.92
& \cellcolor{gray!15}-- \\

& Aloe
& \cellcolor[HTML]{B6D7A8}\textbf{57.73}$_{\pm1.71}$
& 47.70$_{\pm1.75}$
& 40.64$_{\pm1.95}$
& \cellcolor[HTML]{B6D7A8}\textbf{23.71}$_{\pm2.02}$
& \cellcolor[HTML]{B6D7A8}42.45$_{\pm1.86}$
& \cellcolor[HTML]{B6D7A8}1484$_{\pm6}$
& 20.38 & 2.46 \\

& Marmoka-en
& 53.73$_{\pm1.76}$
& \cellcolor[HTML]{B6D7A8}51.67$_{\pm1.99}$
& \cellcolor[HTML]{B6D7A8}\textbf{45.41}$_{\pm1.86}$
& \cellcolor[HTML]{B6D7A8}21.70$_{\pm1.81}$
& \cellcolor[HTML]{B6D7A8}\textbf{43.13}$_{\pm1.86}$
& \cellcolor[HTML]{B6D7A8}1490$_{\pm6}$
& \cellcolor[HTML]{B6D7A8}\textbf{14.14}
& \cellcolor[HTML]{B6D7A8}\textbf{-3.78} \\

& Marmoka-es
& \cellcolor[HTML]{B6D7A8}55.15$_{\pm1.65}$
& \cellcolor[HTML]{B6D7A8}\textbf{53.49}$_{\pm1.78}$
& 39.19$_{\pm2.12}$
& \cellcolor[HTML]{B6D7A8}20.85$_{\pm1.88}$
& \cellcolor[HTML]{B6D7A8}42.17$_{\pm1.86}$
& \cellcolor[HTML]{B6D7A8}\textbf{1599}$_{\pm7}$
& \cellcolor[HTML]{B6D7A8}17.31
& \cellcolor[HTML]{B6D7A8}-0.61 \\

\midrule

\multirow{5}{*}{\textbf{EU}}
& \cellcolor{gray!15}\textit{Llama-3.1-8B}
& \cellcolor{gray!15}38.38$_{\pm1.19}$
& \cellcolor{gray!15}31.10$_{\pm1.33}$
& \cellcolor{gray!15}34.10$_{\pm1.29}$
& \cellcolor{gray!15}14.03$_{\pm0.89}$
& \cellcolor{gray!15}29.40$_{\pm1.18}$
& \cellcolor{gray!15}1351$_{\pm6}$
& \cellcolor{gray!15}11.97
& \cellcolor{gray!15}-- \\

& Aloe
& \cellcolor[HTML]{B6D7A8}41.38$_{\pm1.17}$
& \cellcolor[HTML]{B6D7A8}35.28$_{\pm0.89}$
& 33.12$_{\pm1.13}$
& \cellcolor[HTML]{B6D7A8}16.15$_{\pm0.95}$
& \cellcolor[HTML]{B6D7A8}31.48$_{\pm1.04}$
& \cellcolor[HTML]{B6D7A8}1507$_{\pm6}$
& 13.20 & 1.23 \\

& Latxa
& \cellcolor[HTML]{B6D7A8}\textbf{51.57}$_{\pm1.13}$
& \cellcolor[HTML]{B6D7A8}\textbf{49.02}$_{\pm0.67}$
& \cellcolor[HTML]{B6D7A8}\textbf{45.59}$_{\pm0.85}$
& \cellcolor[HTML]{B6D7A8}\textbf{20.36}$_{\pm1.02}$
& \cellcolor[HTML]{B6D7A8}\textbf{41.64}$_{\pm0.92}$
& \cellcolor[HTML]{B6D7A8}\textbf{1730}$_{\pm7}$
& 13.25 & 1.28 \\

& Marmoka-en
& 37.54$_{\pm1.27}$
& \cellcolor[HTML]{B6D7A8}33.57$_{\pm1.24}$
& 34.05$_{\pm1.25}$
& \cellcolor[HTML]{B6D7A8}15.08$_{\pm0.87}$
& \cellcolor[HTML]{B6D7A8}30.06$_{\pm1.16}$
& \cellcolor[HTML]{B6D7A8}1393$_{\pm6}$
& \cellcolor[HTML]{B6D7A8}9.97
& \cellcolor[HTML]{B6D7A8}-2.00 \\

& Marmoka-es
& 35.88$_{\pm1.12}$
& \cellcolor[HTML]{B6D7A8}35.30$_{\pm1.10}$
& 32.08$_{\pm1.06}$
& \cellcolor[HTML]{B6D7A8}15.56$_{\pm1.31}$
& \cellcolor[HTML]{B6D7A8}29.71$_{\pm1.15}$
& \cellcolor[HTML]{B6D7A8}1516$_{\pm6}$
& \cellcolor[HTML]{B6D7A8}\textbf{8.23}
& \cellcolor[HTML]{B6D7A8}\textbf{-3.74} \\

\bottomrule
\end{tabular}%
}
\caption{Full Med2DBench results by language and backbone. Relax, Strict, Structure, and Transform are MCQA accuracies; Avg. is their mean, and Elo is the Medical Arena rating. Values are mean$_{\pm\mathrm{std}}$; IFgap and CFD are also shown. Within each language, gray rows identify backbones, followed by their adaptations. Green indicates improvement over the backbone; bold marks the best result in each backbone group.}
\label{table:current_models_full}
\end{table*}

\clearpage
 
\subsection{Complete Med2DBench Results of Existing Medical Models}\label{sec:Med2DBench_graphs_discussion}

\begin{figure}[H]
    \centering
    \includegraphics[width=0.9\textwidth]{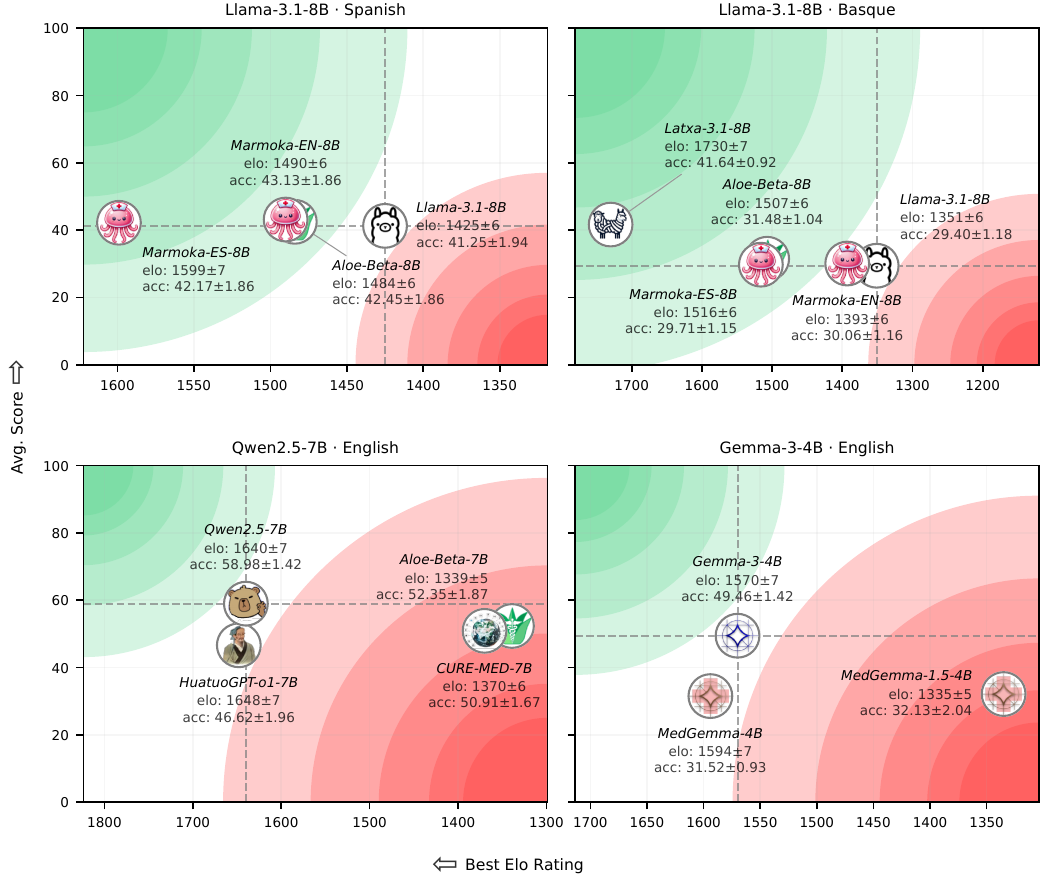}
    \caption{Med2DBench results for medical adaptations of other backbones and languages: \textit{Llama-3.1-8b} in Spanish and Basque, and \textit{Qwen-2.5-7b} and \textit{Gemma-3-4b} in English. In each panel, the x-axis shows the Medical Arena Elo rating and the y-axis the mean MCQA accuracy; models further to the left and higher up perform better. Dashed lines mark the backbone, and the green and red areas indicate models that improve or degrade with respect to it. Elo ratings are only comparable within each panel.}
    \label{fig:other-backbones}
\end{figure}

\autoref{fig:other-backbones} shows the Med2DBench results for medical adaptations of other languages and backbones, with the corresponding numerical results in~\autoref{table:current_models_full}. Each panel places a backbone and its adaptations according to their mean MCQA accuracy and Medical Arena Elo rating, with dashed lines marking the backbone's position. The shaded areas show which models improve or degrade with respect to the backbone, allowing the effect of each adaptation strategy to be compared within each language and architecture.

\subsection{IFgap and IFEval Comparison Results}\label{app:ifeval}
To check whether IFgap reflects instruction following beyond our MCQA settings, we compare it with IFEval on the five models built on \textit{Llama-3.1-8b}, the backbone with the most medical adaptations and the one we use as our main reference in~\autoref{sec:examining}. We use English results and, for IFEval, prompt-level strict accuracy (\autoref{tab:ifeval}). Since we expect both measures to rank the models in the same way, rather than to be linearly related, we use Spearman's rank correlation~\citep{spearman1904proof}. Given the small number of models, we compute exact $p$-values, and we use a one-sided test because the expected direction is known: a smaller IFgap should come with a higher IFEval score.

Both measures rank the models almost identically ($\rho = -0.90$, $p = 0.042$). \textit{Marmoka-en}, the backbone, and \textit{Aloe} combine a small IFgap with IFEval scores between 69 and 75, whereas \textit{HuatuoGPT-o1} and \textit{Ultramedical} show large gaps and fall to 35.5 and 58.6. The correlation remains strong with the other IFEval scores ($\rho$ between $-0.80$ and $-0.90$) and with Kendall's rank correlation~\citep{kendall1938new}, which compares the order of every pair of models: it reaches $-0.80$, as both measures order 9 of the 10 pairs consistently. Removing any single model also keeps $\rho$ at $-0.80$ or below. Relaxed accuracy, in contrast, shows no relation with IFEval ($\rho = -0.20$): \textit{HuatuoGPT-o1} matches its backbone in relaxed accuracy (66.9 vs.\ 66.6) but drops from 73.8 to 35.5 on IFEval, a loss that IFgap captures (49.4 vs.\ 16.9). Since the analysis covers a small number of models from a single family, we take it as supporting evidence rather than a definitive validation.

\begin{table}[h]
    \centering
    \small
    \setlength{\tabcolsep}{4pt}
    \begin{tabular}{lrrrrr}
        \toprule
        & & \multicolumn{2}{c}{IFEval strict} & \multicolumn{2}{c}{IFEval loose} \\
        \cmidrule(lr){3-4} \cmidrule(lr){5-6}
        Model & IFgap $\downarrow$ & Prompt & Instr. & Prompt & Instr. \\
        \midrule
        Marmoka-en        & 14.68 & 74.86 & 82.13 & 79.11 & 85.37 \\
        Llama3.1:8b      & 16.93 & 73.75 & 81.89 & 79.30 & 85.61 \\
        Aloe         & 20.92 & 68.95 & 77.46 & 71.90 & 80.34 \\
        HuatuoGPT-o1      & 49.40 & 35.49 & 50.24 & 35.86 & 50.96 \\
        Ultramedical      & 55.60 & 58.60 & 69.42 & 64.88 & 74.46 \\
        \midrule
        Spearman's $\rho$ & --    & $-0.90$ & $-0.90$ & $-0.80$ & $-0.80$ \\
        \bottomrule
    \end{tabular}
    \caption{IFgap (English) and IFEval accuracy for the five models built on
    Llama3.1:8b, sorted by IFgap. The last row shows the Spearman correlation
    between IFgap and each IFEval score.}
    \label{tab:ifeval}
\end{table}

\newpage
\section{Training Recipe}
\label{app:recipe}

Continual pretraining combines raw text corpora (\autoref{tab:recipe-corpora}) with general-domain instructions (\autoref{tab:recipe-instructions}). The raw corpora contain 5.85B words in three blocks: a medical corpus, mostly in English; a general-domain Basque corpus taken from the Latxa v2 corpus\footnote{\url{https://huggingface.co/datasets/HiTZ/latxa-corpus-v2}}; and a Spanish medical corpus from EriBERTa \citep{de2025eriberta}.

The medical corpus includes medical instruction datasets (Aloe\footnote{\url{https://huggingface.co/datasets/HPAI-BSC/Aloe-Beta-Medical-Collection}} and MIRIAD\footnote{\url{https://huggingface.co/datasets/miriad/miriad-5.8M}}) and the training splits of medical benchmarks (MedMCQA, MedQA, CasiMedicos, and PubMedQA), which were converted to raw text rather than used as instructions. The instructions come from smolTalk\footnote{\url{https://huggingface.co/datasets/HuggingFaceTB/smoltalk}} in two versions: the original responses, and responses regenerated by Qwen-3.5-27B, which include a reasoning trace. No multiple-choice, medical, or format-transformation instructions were included. In total, the instruction data contains 5.05M examples and 3.86B words, and 37.8\% of the examples include a reasoning trace.

Unlike \citet{marmoka}, who use all available English-language raw corpora, we select a subset of the available open-source English corpora. This gives Basque and Spanish a larger share of the training data, with the aim of limiting performance degradation in these lower-resource languages.

\begin{table}[htbp]
\centering
\small
\begin{tabular}{@{}llr@{}}
\toprule
Source & Language & Words \\
\midrule
\multicolumn{3}{@{}l}{\textbf{Medical corpus} (0.5M documents)} \\
\quad MIRIAD              & en       & 1,792,034,007 \\
\quad Aloe                & en       &    24,713,920 \\
\quad MedMCQA             & en       &    19,198,051 \\
\quad MedQA               & zh       &       497,084 \\
\quad CasiMedicos         & es       &        87,729 \\
\quad PubMedQA            & en       &        50,189 \\
\cmidrule(l){3-3}
\quad \textit{Subtotal}   &          & \textit{1,836,580,980} \\
\addlinespace
\multicolumn{3}{@{}l}{\textbf{Basque general-domain corpus}, Latxa v2 (5.7M documents)} \\
\quad FinePDFs            & eu       &   913,919,792 \\
\quad HPLT v1             & eu       &   480,181,928 \\
\quad CulturaX            & eu       &   379,618,467 \\
\quad EusCrawl v2         & eu       &   343,243,426 \\
\quad HPLT v2             & eu       &   207,243,066 \\
\quad ZelaiHandi          & eu       &   170,941,310 \\
\quad Translations        & eu/en/es &   169,174,801 \\
\quad FineWeb2            & eu       &   124,893,221 \\
\quad BOG                 & eu       &    88,919,677 \\
\quad Wikipedia           & eu       &    59,737,512 \\
\quad BOPV                & eu       &    55,253,174 \\
\quad BOTHA               & eu       &    53,861,515 \\
\quad Colossal OSCAR      & eu       &    33,441,035 \\
\quad ParlEus             & eu       &    13,005,412 \\
\quad Aldizkariak         & eu       &    12,939,221 \\
\cmidrule(l){3-3}
\quad \textit{Subtotal}   &          & \textit{3,106,373,557} \\
\addlinespace
\multicolumn{3}{@{}l}{\textbf{Spanish medical corpus} (0.5M documents)} \\
\quad eriBERTa           & es       &   908,300,000 \\
\midrule
\textbf{Total}            &          & \textbf{5,851,254,537} \\
\bottomrule
\end{tabular}
\caption{Raw text corpora used for continual pretraining, in words. Medical instruction datasets and benchmark training splits are included as raw text.}
\label{tab:recipe-corpora}
\end{table}

\newpage

\begin{table}[htbp]
\centering
\small
\begin{tabular}{@{}lrrrrr@{}}
\toprule
 & \multicolumn{2}{c}{Original responses}
 & \multicolumn{3}{c}{Distilled from Qwen-3.5-27B} \\
\cmidrule(lr){2-3} \cmidrule(l){4-6}
Subset & Examples & Words & Examples & Reasoning words & Content words \\
\midrule
apigen-80k                 &    82,312 &     1,124,627 &    82,310 &    10,110,795 &     1,585,034 \\
everyday-conversations     &     8,543 &       185,070 &     8,541 &     3,770,973 &     1,629,450 \\
explore-instruct-rewriting &    30,096 &       605,204 &    30,076 &    57,429,781 &     2,161,090 \\
longalign                  &     3,511 &       446,876 &     3,508 &     3,887,280 &       777,547 \\
persona-role-2k                &     2,027 &       239,617 &     2,027 &     1,980,860 &       147,473 \\
metamathqa-50k             &    47,025 &     4,758,281 &    46,655 &    68,648,397 &     8,083,609 \\
numina-cot-100k            &   105,085 &    21,576,198 &    92,951 &   373,801,284 &    35,370,470 \\
openhermes-100k            &    94,779 &    13,798,736 &    94,243 &   109,737,465 &    36,766,916 \\
self-oss-instruct          &    47,645 &     5,456,834 &    47,635 &    17,250,391 &    12,661,265 \\
smol-constraints           &    34,079 &     3,549,366 &    34,032 &    50,497,663 &     2,771,667 \\
smol-magpie-ultra          & 2,432,648 &   745,028,994 & 1,213,773 & 1,098,073,156 &   722,285,624 \\
smol-rewrite               &    52,808 &     6,014,880 &    52,806 &    58,123,903 &     5,415,289 \\
smol-summarize             &    95,392 &     6,795,976 &    95,386 &   218,309,255 &     3,624,652 \\
systemchats-30k            &   106,126 &    11,658,283 &   105,929 &   118,046,155 &    19,867,058 \\
\midrule
\textbf{Total}             & \textbf{3,142,076} & \textbf{821,238,942}
                           & \textbf{1,909,872} & \textbf{2,189,667,358} & \textbf{853,147,144} \\
\bottomrule
\end{tabular}
\caption{General-domain instructions used during continual pretraining, by SmolTalk subset. The original responses contain no reasoning trace; the distilled responses were regenerated by \textit{Qwen-3.5-27B} and include a reasoning trace followed by the answer. We also included role-playing instructions based on a diverse set of system prompts as persona-rol-2k.}
\label{tab:recipe-instructions}
\end{table}

\clearpage

\section{Extended Results}
\subsection{Final Results with State of the Art Small Models}
\label{app:sota-completo-small}

\begin{figure}[H]
    \centering
    \includegraphics[width=0.95\textwidth]{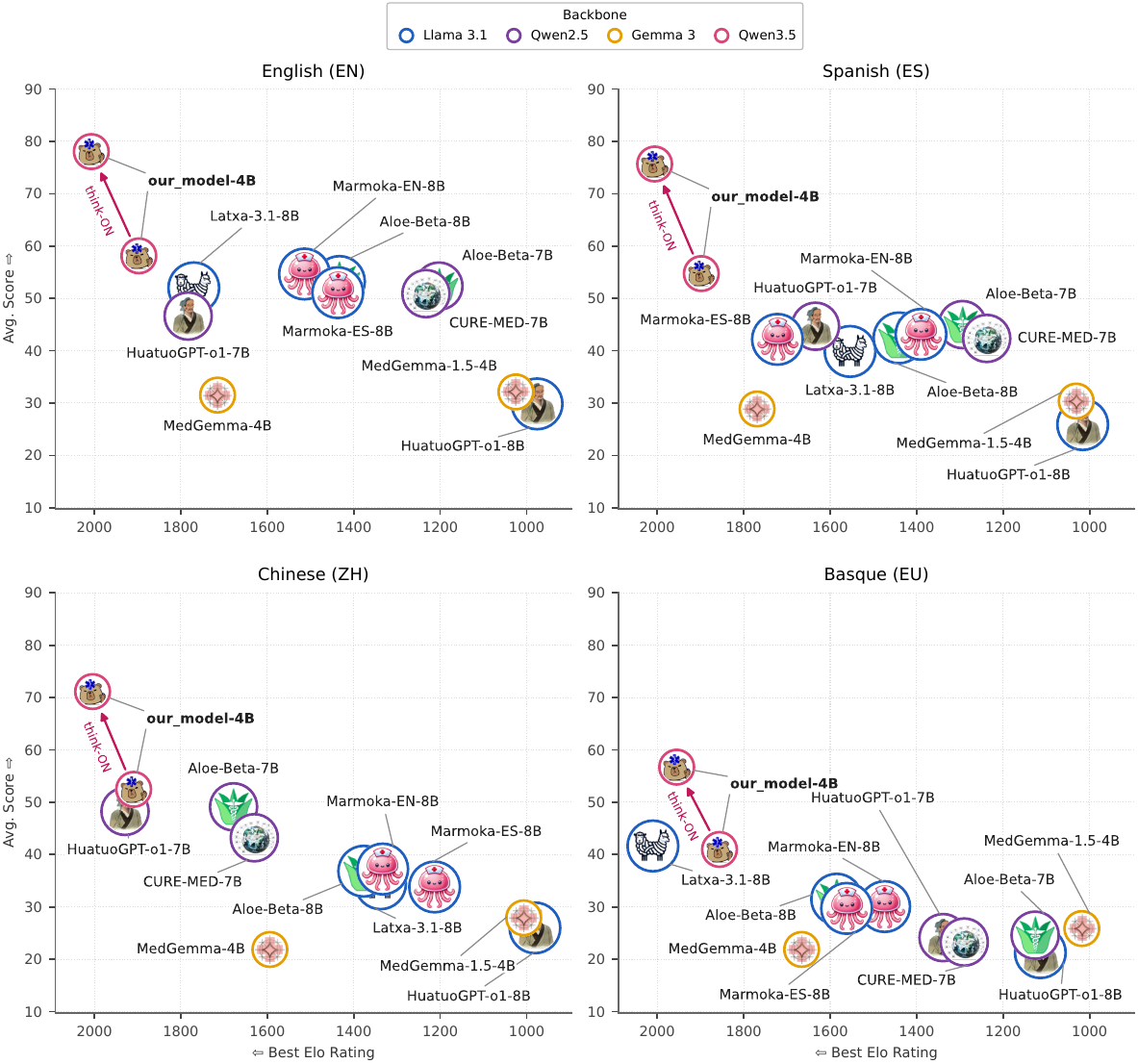}
    \caption{Language-wise comparison of our 4B model with state-of-the-art small medical models on Med2DBench. Each panel shows Medical Arena Elo (x-axis) and average MCQA accuracy across the four evaluation settings (y-axis) for one language: English, Spanish, Chinese, or Basque. Our model is evaluated in \textit{think-ON} and \textit{think-OFF} modes, with an arrow pointing from \textit{think-OFF} to \textit{think-ON} to illustrate the effect of enabling reasoning in the same model. Ring colors indicate backbone families, and circle area is scaled according to model size. Higher values indicate better performance, with higher Elo ratings displayed towards the left.}
    \label{fig:sota-small-languages}
\end{figure}

Figure~\ref{fig:sota-small-languages} extends the aggregated comparison presented in Figure~\ref{fig:sota} by showing the performance of small models separately for English, Spanish, Chinese, and Basque. This language-wise breakdown highlights differences in model performance that may be obscured when averaging across languages.

Tables~\ref{tab:small-results-en}, \ref{tab:small-results-zh}, \ref{tab:small-results-es} and~\ref{tab:small-results-eu} report the full Med2DBench results for English, Chinese, Spanish and Basque, respectively. For each model, they include the MCQA accuracy under the four adversarial settings (Relax, Strict, Structure and Transform), their average, and the Medical Arena Elo rating. Models are grouped by backbone family (\textit{Llama-3.1}, \textit{Gemma-3}, \textit{Qwen-2.5} and \textit{Qwen-3.5}), with our model evaluated in \textit{think-ON} and \textit{think-OFF} modes, so that results can be compared across adaptation strategies, architectures and languages.
\begin{table}[H]
\centering
\small
\setlength{\tabcolsep}{5pt}
\renewcommand{\arraystretch}{1.05}
\begin{tabular}{@{}llcccc!{\vrule width \arrayrulewidth}cc@{}}\toprule
\textbf{Backbone} & \textbf{Model}
& Relax & Strict & Structure
& \multicolumn{1}{c}{Transform}
& \multicolumn{1}{c}{Avg.}
& Elo \\
\hline
\multirow{5}{*}{Llama-3.1 (8B)} & Aloe                         & 68.92$_{\pm1.11}$ & 59.24$_{\pm1.40}$ & 55.55$_{\pm1.88}$ & 29.22$_{\pm2.33}$ & 53.23$_{\pm1.68}$ & 1433$_{\pm6}$  \\
                                & HuatuoGPT-o1                        & 66.89$_{\pm1.74}$ & 17.23$_{\pm1.49}$ & 13.17$_{\pm1.43}$ & 22.08$_{\pm2.51}$ & 29.84$_{\pm1.79}$ & 976$_{\pm4}$  \\
                                & Marmoka-en                         & 65.67$_{\pm1.43}$ & 63.66$_{\pm2.01}$ & 61.62$_{\pm1.87}$ & 27.69$_{\pm2.33}$ & 54.66$_{\pm1.91}$ & 1514$_{\pm6}$  \\
                                & Marmoka-es                          & 62.63$_{\pm1.84}$ & 60.11$_{\pm1.63}$ & 55.67$_{\pm1.47}$ & 25.93$_{\pm2.24}$ & 51.09$_{\pm1.80}$ & 1437$_{\pm6}$  \\
                                & Latxa                              & 65.23$_{\pm1.25}$ & 57.94$_{\pm1.66}$ & 59.51$_{\pm1.24}$ & 25.38$_{\pm2.19}$ & 52.02$_{\pm1.59}$ & 1770$_{\pm7}$  \\
\cdashline{1-8}
\multirow{2}{*}{Gemma-3 (4B)}   & MedGemma                            & 61.62$_{\pm1.13}$ & 0.03$_{\pm0.05}$ & 57.74$_{\pm1.16}$ & 6.67$_{\pm1.37}$ & 31.52$_{\pm0.93}$ & 1715$_{\pm7}$  \\
                                & MedGemma1.5                        & 57.33$_{\pm1.95}$ & 26.71$_{\pm2.08}$ & 28.64$_{\pm2.24}$ & 15.85$_{\pm1.89}$ & 32.13$_{\pm2.04}$ & 1025$_{\pm4}$  \\
\cdashline{1-8}
\multirow{3}{*}{Qwen-2.5 (7B)}  & Aloe                          & 71.57$_{\pm1.37}$ & 64.62$_{\pm1.80}$ & 51.59$_{\pm1.99}$ & 21.61$_{\pm2.31}$ & 52.35$_{\pm1.87}$ & 1203$_{\pm5}$  \\
                                & HuatuoGPT-o1                        & 71.97$_{\pm1.12}$ & 53.92$_{\pm2.14}$ & 31.66$_{\pm2.30}$ & 28.92$_{\pm2.28}$ & 46.62$_{\pm1.96}$ & 1783$_{\pm7}$  \\
                                & CURE-Med                           & 66.92$_{\pm1.50}$ & 61.23$_{\pm1.54}$ & 54.00$_{\pm1.56}$ & 21.49$_{\pm2.06}$ & 50.91$_{\pm1.67}$ & 1233$_{\pm5}$  \\
\cdashline{1-8}
\multirow{2}{*}{Qwen-3.5 (4B)}  & Our model$_{\textit{think-OFF}}$    & 69.04$_{\pm1.66}$ & 67.55$_{\pm1.60}$ & 67.09$_{\pm1.55}$ & 28.83$_{\pm2.53}$ & 58.13$_{\pm1.84}$ & 1897$_{\pm8}$  \\
                                & Our model$_{\textit{think-ON}}$     & \textbf{83.47}$_{\pm1.05}$ & \textbf{81.79}$_{\pm1.22}$ & \textbf{78.61}$_{\pm1.18}$ & \textbf{68.33}$_{\pm2.05}$ & \textbf{78.05}$_{\pm1.38}$ & \textbf{2007}$_{\pm8}$  \\
\bottomrule
\end{tabular}
\caption{English (EN) results across all models. Scores are reported as mean$_{\pm\text{std}}$; Avg. is the mean over Relax, Strict, Structure and Transform.
Blocks group models by backbone family: \textit{Llama}, \textit{Gemma}, \textit{Qwen~2.5},
and \textit{Qwen~3.5}, from top to bottom. Best result per column in bold.}
\label{tab:small-results-en}
\end{table}

\begin{table}[H]
\centering
\small
\setlength{\tabcolsep}{5pt}
\renewcommand{\arraystretch}{1.05}
\begin{tabular}{@{}llcccc!{\vrule width \arrayrulewidth}cc@{}}
\toprule
\textbf{Backbone} & \textbf{Model}
& Relax & Strict & Structure
& \multicolumn{1}{c}{Transform}
& \multicolumn{1}{c}{Avg.}
& Elo \\
\hline
\multirow{5}{*}{Llama-3.1 (8B)} & Aloe                         & 55.27$_{\pm1.94}$ & 42.12$_{\pm2.12}$ & 26.83$_{\pm1.68}$ & 23.04$_{\pm2.08}$ & 36.82$_{\pm1.96}$ & 1377$_{\pm6}$  \\
                                & HuatuoGPT-o1                        & 52.48$_{\pm2.26}$ & 18.41$_{\pm1.65}$ & 16.93$_{\pm1.66}$ & 16.15$_{\pm2.24}$ & 25.99$_{\pm1.95}$ & 981$_{\pm4}$  \\
                                & Marmoka-en                         & 51.14$_{\pm2.22}$ & 50.88$_{\pm1.82}$ & 27.64$_{\pm1.76}$ & 19.24$_{\pm1.92}$ & 37.23$_{\pm1.93}$ & 1333$_{\pm5}$  \\
                                & Marmoka-es                          & 47.31$_{\pm2.05}$ & 46.89$_{\pm2.21}$ & 23.90$_{\pm1.91}$ & 17.12$_{\pm1.97}$ & 33.81$_{\pm2.04}$ & 1213$_{\pm5}$  \\
                                & Latxa                              & 51.43$_{\pm1.71}$ & 48.97$_{\pm1.89}$ & 20.43$_{\pm1.52}$ & 16.80$_{\pm1.92}$ & 34.41$_{\pm1.76}$ & 1338$_{\pm5}$  \\
\cdashline{1-8}
\multirow{2}{*}{Gemma-3 (4B)}   & MedGemma                            & 51.01$_{\pm1.25}$ & 2.43$_{\pm1.18}$ & 27.36$_{\pm1.41}$ & 6.63$_{\pm1.38}$ & 21.86$_{\pm1.31}$ & 1594$_{\pm7}$  \\
                                & MedGemma1.5                       & 45.16$_{\pm2.20}$ & 37.90$_{\pm2.07}$ & 14.80$_{\pm1.83}$ & 13.79$_{\pm1.45}$ & 27.91$_{\pm1.89}$ & 1007$_{\pm4}$  \\
\cdashline{1-8}
\multirow{3}{*}{Qwen-2.5 (7B)}  & Aloe                         & 70.98$_{\pm1.38}$ & 67.17$_{\pm1.50}$ & 35.00$_{\pm1.85}$ & 23.27$_{\pm2.23}$ & 49.11$_{\pm1.74}$ & 1678$_{\pm7}$  \\
                                & HuatuoGPT-o1                        & 72.22$_{\pm1.70}$ & 71.41$_{\pm1.39}$ & 19.51$_{\pm1.84}$ & 29.87$_{\pm2.48}$ & 48.25$_{\pm1.85}$ & 1929$_{\pm8}$  \\
                                & CURE-Med                            & 66.42$_{\pm1.42}$ & 62.22$_{\pm1.85}$ & 20.63$_{\pm1.61}$ & 23.55$_{\pm1.84}$ & 43.21$_{\pm1.68}$ & 1630$_{\pm7}$  \\
\cdashline{1-8}
\multirow{2}{*}{Qwen-3.5 (4B)}  & Our model$_{\textit{think-OFF}}$   & 67.40$_{\pm1.60}$ & 66.61$_{\pm1.77}$ & 46.01$_{\pm1.83}$ & 29.82$_{\pm2.39}$ & 52.46$_{\pm1.90}$ & 1909$_{\pm8}$  \\
                                & Our model$_{\textit{think-ON}}$     & \textbf{81.75}$_{\pm1.13}$ & \textbf{81.20}$_{\pm1.25}$ & \textbf{54.58}$_{\pm2.48}$ & \textbf{67.01}$_{\pm1.90}$ & \textbf{71.14}$_{\pm1.69}$ & \textbf{2004}$_{\pm8}$  \\
\bottomrule
\end{tabular}
\caption{Chinese (ZH) results across all models. Scores are reported as mean$_{\pm\text{std}}$; Avg. is the mean over Relax, Strict, Structure and Transform.
Blocks group models by backbone family: \textit{Llama}, \textit{Gemma}, \textit{Qwen-2.5}, and \textit{Qwen-3.5}, from top to bottom. Best result per column in bold.}
\label{tab:small-results-zh}
\end{table}

\begin{table}[H]
\centering
\small
\setlength{\tabcolsep}{5pt}
\renewcommand{\arraystretch}{1.05}
\begin{tabular}{@{}llcccc!{\vrule width \arrayrulewidth}cc@{}}
\toprule
\textbf{Backbone} & \textbf{Model}
& Relax & Strict & Structure
& \multicolumn{1}{c}{Transform}
& \multicolumn{1}{c}{Avg.}
& Elo \\
\hline
\multirow{5}{*}{Llama-3.1 (8B)} & Aloe                         & 57.73$_{\pm1.71}$ & 47.70$_{\pm1.75}$ & 40.64$_{\pm1.95}$ & 23.71$_{\pm2.02}$ & 42.45$_{\pm1.86}$ & 1441$_{\pm6}$  \\
                                & HuatuoGPT-o1                        & 56.47$_{\pm2.17}$ & 11.05$_{\pm1.51}$ & 18.55$_{\pm1.58}$ & 17.43$_{\pm2.02}$ & 25.88$_{\pm1.82}$ & 1016$_{\pm4}$  \\
                                & Marmoka-en                          & 53.73$_{\pm1.76}$ & 51.67$_{\pm1.99}$ & 45.41$_{\pm1.86}$ & 21.70$_{\pm1.81}$ & 43.13$_{\pm1.86}$ & 1390$_{\pm6}$  \\
                                & Marmoka-es                          & 55.15$_{\pm1.65}$ & 53.49$_{\pm1.78}$ & 39.19$_{\pm2.12}$ & 20.85$_{\pm1.88}$ & 42.17$_{\pm1.86}$ & 1722$_{\pm7}$  \\
                                & Latxa                               & 53.41$_{\pm1.44}$ & 50.17$_{\pm1.39}$ & 35.24$_{\pm1.87}$ & 20.61$_{\pm2.27}$ & 39.86$_{\pm1.74}$ & 1554$_{\pm6}$  \\
\cdashline{1-8}
\multirow{2}{*}{Gemma-3 (4B)}   & MedGemma                            & 56.53$_{\pm1.24}$ & 2.94$_{\pm0.90}$ & 49.05$_{\pm1.18}$ & 6.97$_{\pm1.50}$ & 28.87$_{\pm1.21}$ & 1769$_{\pm7}$  \\
                                & MedGemma1.5                        & 49.51$_{\pm1.68}$ & 38.80$_{\pm2.09}$ & 18.07$_{\pm1.92}$ & 15.13$_{\pm1.86}$ & 30.38$_{\pm1.89}$ & 1031$_{\pm4}$  \\
\cdashline{1-8}
\multirow{3}{*}{Qwen-2.5 (7B)}  & Aloe                          & 65.80$_{\pm1.39}$ & 61.88$_{\pm1.70}$ & 32.53$_{\pm2.22}$ & 19.75$_{\pm2.12}$ & 44.99$_{\pm1.86}$ & 1294$_{\pm5}$  \\
                                & HuatuoGPT-o1                        & 66.01$_{\pm1.39}$ & 65.36$_{\pm1.57}$ & 20.23$_{\pm1.84}$ & 27.13$_{\pm2.02}$ & 44.68$_{\pm1.71}$ & 1634$_{\pm7}$  \\
                                & CURE-Med                            & 59.46$_{\pm1.63}$ & 56.52$_{\pm1.62}$ & 33.98$_{\pm1.74}$ & 19.44$_{\pm2.14}$ & 42.35$_{\pm1.78}$ & 1238$_{\pm5}$  \\
\cdashline{1-8}
\multirow{2}{*}{Qwen-3.5 (4B)}  & Our model$_{\textit{think-OFF}}$    & 65.09$_{\pm1.81}$ & 64.10$_{\pm1.67}$ & 61.63$_{\pm1.50}$ & 28.15$_{\pm2.75}$ & 54.74$_{\pm1.93}$ & 1898$_{\pm8}$  \\
                                & Our model$_{\textit{think-ON}}$     & \textbf{81.35}$_{\pm1.44}$ & \textbf{81.24}$_{\pm1.11}$ & \textbf{73.30}$_{\pm1.58}$ & \textbf{66.81}$_{\pm2.19}$ & \textbf{75.68}$_{\pm1.58}$ & \textbf{2006}$_{\pm8}$  \\
\bottomrule
\end{tabular}
\caption{Spanish (ES) results across all models. Scores are reported as mean$_{\pm\text{std}}$; Avg. is the mean over Relax, Strict, Structure and Transform.
Blocks group models by backbone family: \textit{Llama}, \textit{Gemma}, \textit{Qwen-2.5}, and \textit{Qwen-3.5}, from top to bottom. Best result per column in bold.}
\label{tab:small-results-es}
\end{table}

\begin{table}[H]
\centering
\small
\setlength{\tabcolsep}{5pt}
\renewcommand{\arraystretch}{1.05}
\begin{tabular}{@{}llcccc!{\vrule width \arrayrulewidth}cc@{}}
\toprule
\textbf{Backbone} & \textbf{Model}
& Relax & Strict & Structure
& \multicolumn{1}{c}{Transform}
& \multicolumn{1}{c}{Avg.}
& Elo \\
\hline
\multirow{5}{*}{Llama-3.1 (8B)} & Aloe                         & 41.38$_{\pm1.17}$ & 35.28$_{\pm0.89}$ & 33.12$_{\pm1.13}$ & 16.15$_{\pm0.95}$ & 31.48$_{\pm1.04}$ & 1585$_{\pm7}$  \\
                                & HuatuoGPT-o1                        & 38.49$_{\pm1.18}$ & 10.18$_{\pm0.91}$ & 23.02$_{\pm1.38}$ & 13.30$_{\pm1.27}$ & 21.25$_{\pm1.19}$ & 1114$_{\pm4}$  \\
                                & Marmoka-en                          & 37.54$_{\pm1.27}$ & 33.57$_{\pm1.24}$ & 34.05$_{\pm1.25}$ & 15.08$_{\pm0.87}$ & 30.06$_{\pm1.16}$ & 1474$_{\pm6}$  \\
                                & Marmoka-es                         & 35.88$_{\pm1.12}$ & 35.30$_{\pm1.10}$ & 32.08$_{\pm1.06}$ & 15.56$_{\pm1.31}$ & 29.71$_{\pm1.15}$ & 1562$_{\pm6}$  \\
                                & Latxa                               & 51.57$_{\pm1.13}$ & 49.02$_{\pm0.67}$ & 45.59$_{\pm0.85}$ & 20.36$_{\pm1.02}$ & 41.64$_{\pm0.92}$ & \textbf{2010}$_{\pm8}$  \\
\cdashline{1-8}
\multirow{2}{*}{Gemma-3 (4B)}   & MedGemma                            & 39.85$_{\pm0.57}$ & 4.94$_{\pm0.65}$ & 36.94$_{\pm0.68}$ & 5.75$_{\pm0.69}$ & 21.87$_{\pm0.65}$ & 1666$_{\pm7}$  \\
                                & MedGemma1.5                        & 38.28$_{\pm1.15}$ & 33.30$_{\pm1.36}$ & 19.62$_{\pm1.12}$ & 12.25$_{\pm1.24}$ & 25.86$_{\pm1.22}$ & 1018$_{\pm4}$  \\
\cdashline{1-8}
\multirow{3}{*}{Qwen 2.5 (7B)}  & Aloe                          & 35.08$_{\pm1.69}$ & 30.87$_{\pm1.44}$ & 22.94$_{\pm1.46}$ & 9.47$_{\pm0.89}$ & 24.59$_{\pm1.37}$ & 1126$_{\pm5}$  \\
                                & HuatuoGPT-o1                        & 34.67$_{\pm0.85}$ & 33.82$_{\pm0.93}$ & 15.14$_{\pm1.49}$ & 12.90$_{\pm1.03}$ & 24.13$_{\pm1.08}$ & 1339$_{\pm5}$  \\
                                & CURE-Med                            & 34.72$_{\pm1.27}$ & 25.64$_{\pm1.05}$ & 23.71$_{\pm1.22}$ & 9.06$_{\pm0.72}$ & 23.28$_{\pm1.07}$ & 1290$_{\pm5}$  \\
\cdashline{1-8}
\multirow{2}{*}{Qwen 3.5 (4B)}  & Our model$_{\textit{think-OFF}}$    & 50.88$_{\pm0.92}$ & 48.67$_{\pm1.20}$ & 46.45$_{\pm1.21}$ & 17.88$_{\pm1.03}$ & 40.97$_{\pm1.09}$ & 1856$_{\pm8}$  \\
                                & Our model$_{\textit{think-ON}}$     & \textbf{61.92}$_{\pm0.77}$ & \textbf{61.52}$_{\pm0.93}$ & \textbf{57.01}$_{\pm0.72}$ & \textbf{46.33}$_{\pm1.24}$ & \textbf{56.70}$_{\pm0.92}$ & 1955$_{\pm8}$  \\
\bottomrule
\end{tabular}
\caption{Basque (EU) results across all models. Scores are reported as mean$_{\pm\text{std}}$; Avg. is the mean over Relax, Strict, Structure and Transform.
Blocks group models by backbone family: \textit{Llama}, \textit{Gemma}, \textit{Qwen-2.5}, and \textit{Qwen-3.5}, from top to bottom. Best result per column in bold.}
\label{tab:small-results-eu}
\end{table}
\clearpage

\subsection{Final Results with State of the Art Large Models}
\label{app:large_results}

\begin{figure}[H]
    \centering
    \includegraphics[width=0.95\textwidth]{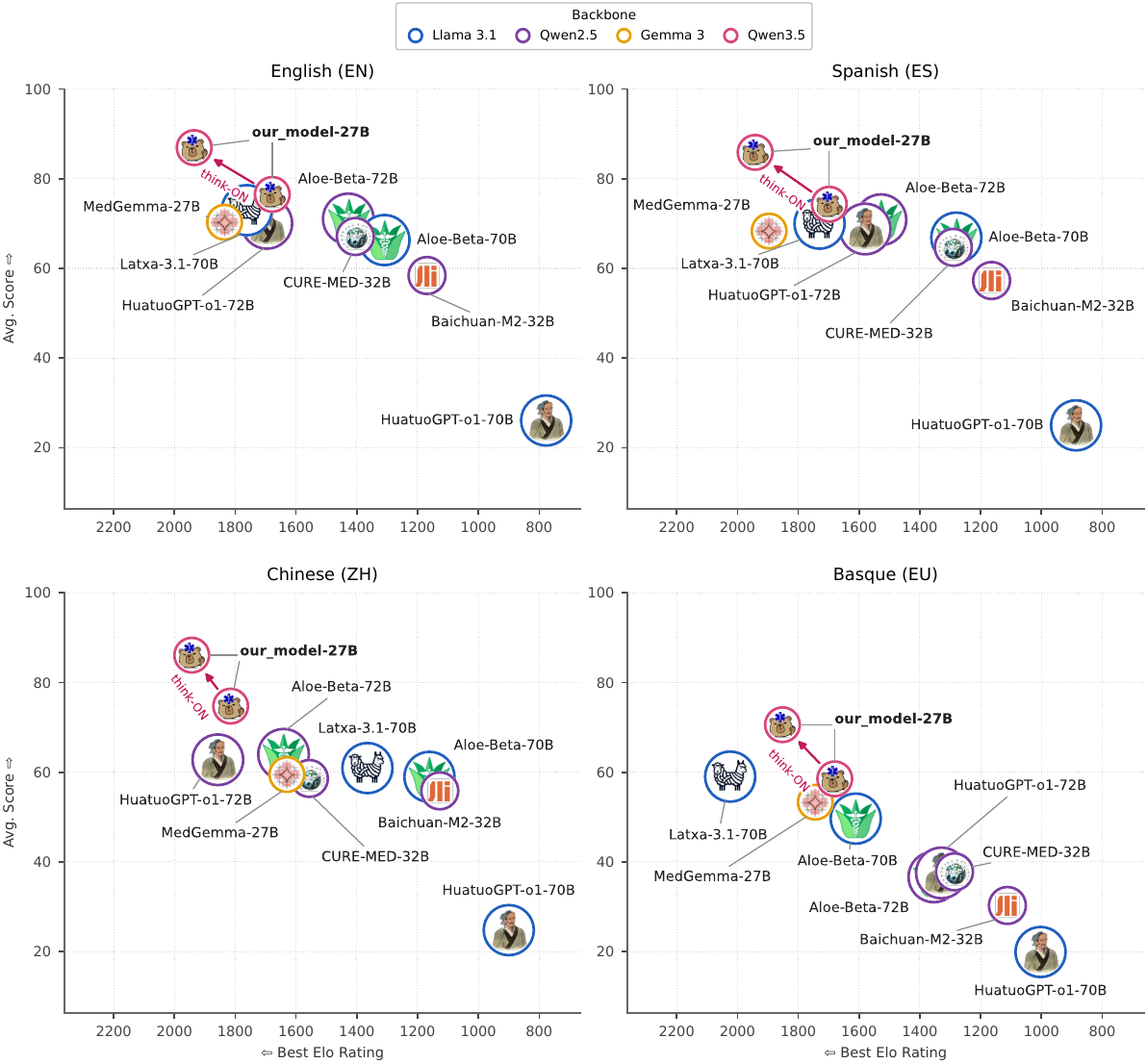}
    \caption{Language-wise comparison of our 27B model with state-of-the-art large medical models on Med2DBench. Each panel shows Medical Arena Elo (x-axis) and average MCQA accuracy across the four evaluation settings (y-axis) for one language: English, Spanish, Chinese, or Basque. Our model is evaluated in \textit{think-ON} and \textit{think-OFF} modes, with an arrow pointing from \textit{think-OFF} to \textit{think-ON} to illustrate the effect of enabling reasoning in the same model. Ring colors indicate backbone families, and circle area is scaled according to model size. Higher values indicate better performance, with higher Elo ratings displayed towards the left.}
    \label{fig:sota-large-languages}
\end{figure}

Figure~\ref{fig:sota-large-languages} extends the aggregated comparison presented in Figure~\ref{fig:sota} by showing the performance of large models separately for English, Spanish, Chinese, and Basque. As with the small models, this language-wise breakdown provides a more detailed view of performance differences across languages.

\FloatBarrier

Tables~\ref{tab:large_en}, \ref{tab:large_zh}, \ref{tab:large_es}, and~\ref{tab:large_eu} report the full Med2DBench results for large models in English, Chinese, Spanish, and Basque, respectively. Each table includes MCQA accuracy under the relaxed reference setting and the three adversarial settings (strict, structure, and transform), their average, and the Medical Arena Elo rating. Models are grouped by backbone and size. Our 27B model is evaluated in \textit{think-ON} and \textit{think-OFF} modes.

\begin{table}[H]
\centering
\small
\setlength{\tabcolsep}{4pt}
\renewcommand{\arraystretch}{1.05}
\resizebox{\textwidth}{!}{%
\begin{tabular}{@{}llcccc!{\vrule width \arrayrulewidth}cc@{}}
\toprule
\textbf{Backbone} & \textbf{Model}
& Relax & Strict & Structure
& \multicolumn{1}{c}{Transform}
& \multicolumn{1}{c}{Avg.}
& Elo \\
\hline
\multirow{3}{*}{Llama-3.1 (70B)} & Aloe  & $81.74_{\pm 0.80}$ & $81.20_{\pm 1.14}$ & $64.26_{\pm 2.36}$ & $38.08_{\pm 2.32}$ & $66.32_{\pm 1.66}$ & $1309_{\pm 5}$ \\
 & HuatuoGPT-o1  & $85.42_{\pm 1.02}$ & $3.97_{\pm 0.92}$ & $2.49_{\pm 0.82}$ & $12.44_{\pm 1.71}$ & $26.08_{\pm 1.12}$ & $777_{\pm 3}$ \\
 & Latxa  & $81.99_{\pm 0.86}$ & $81.82_{\pm 0.97}$ & $78.06_{\pm 2.03}$ & $50.10_{\pm 2.53}$ & $72.99_{\pm 1.60}$ & $1762_{\pm 7}$ \\
\cdashline{1-8}
Gemma-3 (27B) & MedGemma  & $77.86_{\pm 1.00}$ & $76.80_{\pm 1.28}$ & $75.68_{\pm 1.24}$ & $50.84_{\pm 2.19}$ & $70.30_{\pm 1.43}$ & $1835_{\pm 8}$ \\
\cdashline{1-8}
\multirow{2}{*}{Qwen-2.5 (72B)} & Aloe  & $83.35_{\pm 1.21}$ & $82.93_{\pm 1.20}$ & $69.91_{\pm 2.46}$ & $47.95_{\pm 2.34}$ & $71.04_{\pm 1.80}$ & $1428_{\pm 6}$ \\
 & HuatuoGPT-o1  & $83.89_{\pm 1.02}$ & $81.52_{\pm 1.20}$ & $61.34_{\pm 3.10}$ & $53.46_{\pm 2.56}$ & $70.05_{\pm 1.97}$ & $1696_{\pm 7}$ \\
\cdashline{1-8}
\multirow{2}{*}{Qwen-2.5 (32B)} & \rev{Baichuan-M2} & $82.02_{\pm 1.45}$ & $81.85_{\pm 1.27}$ & $47.64_{\pm 1.93}$ & $22.18_{\pm 2.06}$ & $58.42_{\pm 1.68}$ & $1169_{\pm 5}$ \\
 & CURE-Med  & $79.92_{\pm 0.92}$ & $79.87_{\pm 0.77}$ & $70.12_{\pm 1.32}$ & $38.52_{\pm 2.57}$ & $67.11_{\pm 1.40}$ & $1405_{\pm 6}$ \\
\cdashline{1-8}
\multirow{2}{*}{Qwen-3.5 (27B)} & Our model$_{\textit{think-OFF}}$ & $83.82_{\pm 1.09}$ & $83.18_{\pm 1.39}$ & $81.92_{\pm 1.34}$ & $57.13_{\pm 2.26}$ & $76.51_{\pm 1.52}$ & $1678_{\pm 7}$ \\
 & Our model$_{\textit{think-ON}}$ & $\mathbf{89.88}_{\pm 0.63}$ & $\mathbf{88.06}_{\pm 0.72}$ & $\mathbf{86.34}_{\pm 0.78}$ & $\mathbf{83.42}_{\pm 1.43}$ & $\mathbf{86.93}_{\pm 0.89}$ & $\mathbf{1935}_{\pm 8}$ \\
\bottomrule
\end{tabular}%
}
\caption{English (EN) results for large models.  Scores are reported as mean$_{\pm\mathrm{std}}$; Avg. is the mean over Relax, Strict, Structure, and Transform. Blocks group models by backbone: \textit{Llama-3.1} (70B), \textit{Gemma-3} (27B), \textit{Qwen-2.5} (72B), \textit{Qwen-2.5} (32B), and \textit{Qwen-3.5} (27B). Best result per column in bold.}
\label{tab:large_en}
\end{table}

\begin{table}[H]
\centering
\small
\setlength{\tabcolsep}{4pt}
\renewcommand{\arraystretch}{1.05}
\resizebox{\textwidth}{!}{%
\begin{tabular}{@{}llcccc!{\vrule width \arrayrulewidth}cc@{}}
\toprule
\textbf{Backbone} & \textbf{Model}
& Relax & Strict & Structure
& \multicolumn{1}{c}{Transform}
& \multicolumn{1}{c}{Avg.}
& Elo \\
\hline
\multirow{3}{*}{Llama-3.1 (70B)} & Aloe  & $77.58_{\pm 1.25}$ & $76.84_{\pm 1.09}$ & $43.68_{\pm 2.27}$ & $37.79_{\pm 2.40}$ & $58.97_{\pm 1.75}$ & $1161_{\pm 5}$ \\
 & HuatuoGPT-o1  & $80.48_{\pm 1.33}$ & $6.08_{\pm 1.22}$ & $0.63_{\pm 0.46}$ & $11.96_{\pm 1.76}$ & $24.79_{\pm 1.19}$ & $900_{\pm 4}$ \\
 & Latxa  & $76.88_{\pm 1.24}$ & $76.30_{\pm 1.52}$ & $46.29_{\pm 2.32}$ & $44.23_{\pm 2.72}$ & $60.93_{\pm 1.95}$ & $1365_{\pm 6}$ \\
\cdashline{1-8}
Gemma-3 (27B) & MedGemma  & $72.76_{\pm 1.30}$ & $71.77_{\pm 1.65}$ & $48.96_{\pm 2.09}$ & $44.46_{\pm 2.84}$ & $59.49_{\pm 1.97}$ & $1630_{\pm 7}$ \\
\cdashline{1-8}
\multirow{2}{*}{Qwen-2.5 (72B)} & Aloe  & $83.66_{\pm 0.92}$ & $83.03_{\pm 1.18}$ & $42.29_{\pm 2.67}$ & $47.05_{\pm 2.88}$ & $64.01_{\pm 1.91}$ & $1641_{\pm 7}$ \\
 & HuatuoGPT-o1  & $84.11_{\pm 1.08}$ & $82.99_{\pm 1.33}$ & $31.49_{\pm 2.01}$ & $52.53_{\pm 2.19}$ & $62.78_{\pm 1.65}$ & $1857_{\pm 8}$ \\
\cdashline{1-8}
\multirow{2}{*}{Qwen-2.5 (32B)} & \rev{Baichuan-M2} & $79.43_{\pm 1.73}$ & $79.35_{\pm 1.44}$ & $41.52_{\pm 2.20}$ & $23.08_{\pm 2.23}$ & $55.85_{\pm 1.90}$ & $1127_{\pm 5}$ \\
 & CURE-Med  & $80.42_{\pm 0.89}$ & $80.52_{\pm 0.94}$ & $35.28_{\pm 2.73}$ & $38.23_{\pm 2.76}$ & $58.61_{\pm 1.83}$ & $1556_{\pm 6}$ \\
\cdashline{1-8}
\multirow{2}{*}{Qwen-3.5 (27B)} & Our model$_{\textit{think-OFF}}$  & $81.84_{\pm 1.43}$ & $81.39_{\pm 1.64}$ & $78.53_{\pm 1.35}$ & $57.23_{\pm 2.39}$ & $74.75_{\pm 1.70}$ & $1815_{\pm 8}$ \\
 & Our model$_{\textit{think-ON}}$  & $\mathbf{88.61}_{\pm 0.83}$ & $\mathbf{88.51}_{\pm 0.80}$ & $\mathbf{84.14}_{\pm 1.25}$ & $\mathbf{83.19}_{\pm 1.46}$ & $\mathbf{86.11}_{\pm 1.09}$ & $\mathbf{1943}_{\pm 8}$ \\
\bottomrule
\end{tabular}%
}
\caption{Chinese (ZH) results for large models. Scores are reported as mean$_{\pm\mathrm{std}}$; Avg. is the mean over Relax, Strict, Structure, and Transform. Blocks group models by backbone: \textit{Llama-3.1} (70B), \textit{Gemma-3} (27B), \textit{Qwen-2.5} (72B), \textit{Qwen-2.5} (32B), and \textit{Qwen-3.5} (27B). Best result per column in bold.}
\label{tab:large_zh}
\end{table}

\begin{table}[H]
\centering
\small
\setlength{\tabcolsep}{4pt}
\renewcommand{\arraystretch}{1.05}
\resizebox{\textwidth}{!}{%
\begin{tabular}{@{}llcccc!{\vrule width \arrayrulewidth}cc@{}}
\toprule
\textbf{Backbone} & \textbf{Model}
& Relax & Strict & Structure
& \multicolumn{1}{c}{Transform}
& \multicolumn{1}{c}{Avg.}
& Elo \\
\hline
\multirow{3}{*}{Llama-3.1 (70B)} & Aloe  & $79.61_{\pm 1.08}$ & $79.23_{\pm 1.07}$ & $69.76_{\pm 2.00}$ & $38.89_{\pm 2.59}$ & $66.87_{\pm 1.69}$ & $1280_{\pm 5}$ \\
 & HuatuoGPT-o1 & $83.48_{\pm 1.01}$ & $4.62_{\pm 1.10}$ & $1.02_{\pm 0.54}$ & $10.89_{\pm 1.42}$ & $25.00_{\pm 1.02}$ & $886_{\pm 3}$ \\
 & Latxa & $79.67_{\pm 1.09}$ & $79.14_{\pm 1.02}$ & $73.90_{\pm 1.55}$ & $47.24_{\pm 2.73}$ & $69.99_{\pm 1.60}$ & $1730_{\pm 7}$ \\
\cdashline{1-8}
Gemma-3 (27B) & MedGemma  & $76.07_{\pm 0.97}$ & $75.12_{\pm 1.35}$ & $73.42_{\pm 1.49}$ & $48.73_{\pm 1.90}$ & $68.34_{\pm 1.43}$ & $1896_{\pm 8}$ \\
\cdashline{1-8}
\multirow{2}{*}{Qwen-2.5 (72B)} & Aloe & $81.25_{\pm 1.01}$ & $80.95_{\pm 0.97}$ & $73.34_{\pm 2.76}$ & $47.91_{\pm 2.38}$ & $70.86_{\pm 1.78}$ & $1528_{\pm 6}$ \\
 & HuatuoGPT-o1 & $81.58_{\pm 1.00}$ & $79.93_{\pm 1.37}$ & $61.34_{\pm 2.66}$ & $52.30_{\pm 2.68}$ & $68.79_{\pm 1.93}$ & $1580_{\pm 7}$ \\
\cdashline{1-8}
\multirow{2}{*}{Qwen-2.5 (32B)} & \rev{Baichuan-M2} & $79.57_{\pm 1.15}$ & $79.24_{\pm 1.37}$ & $44.05_{\pm 2.60}$ & $26.33_{\pm 1.91}$ & $57.30_{\pm 1.76}$ & $1164_{\pm 5}$ \\
 & CURE-Med & $77.78_{\pm 0.83}$ & $77.59_{\pm 0.67}$ & $66.80_{\pm 1.70}$ & $36.67_{\pm 2.09}$ & $64.71_{\pm 1.32}$ & $1290_{\pm 5}$ \\
\cdashline{1-8}
\multirow{2}{*}{Qwen-3.5 (27B)} & Our model$_{\textit{think-OFF}}$  & $80.86_{\pm 1.37}$ & $79.89_{\pm 1.24}$ & $80.65_{\pm 1.19}$ & $55.87_{\pm 2.11}$ & $74.32_{\pm 1.48}$ & $1698_{\pm 7}$ \\
 & Our model$_{\textit{think-ON}}$  & $\mathbf{88.07}_{\pm 0.68}$ & $\mathbf{87.37}_{\pm 0.73}$ & $\mathbf{85.44}_{\pm 0.91}$ & $\mathbf{82.64}_{\pm 1.36}$ & $\mathbf{85.88}_{\pm 0.92}$ & $\mathbf{1942}_{\pm 8}$ \\
\bottomrule
\end{tabular}%
}
\caption{Spanish (ES) results for large models. Scores are reported as mean$_{\pm\mathrm{std}}$; Avg. is the mean over Relax, Strict, Structure, and Transform. Blocks group models by backbone: \textit{Llama-3.1} (70B), \textit{Gemma-3} (27B), \textit{Qwen-2.5} (72B), \textit{Qwen-2.5} (32B), and \textit{Qwen-3.5} (27B). Best result per column in bold.}
\label{tab:large_es}
\end{table}

\begin{table}[H]
\centering
\small
\setlength{\tabcolsep}{4pt}
\renewcommand{\arraystretch}{1.05}
\resizebox{\textwidth}{!}{%
\begin{tabular}{@{}llcccc!{\vrule width \arrayrulewidth}cc@{}}
\toprule
\textbf{Backbone} & \textbf{Model}
& Relax & Strict & Structure
& \multicolumn{1}{c}{Transform}
& \multicolumn{1}{c}{Avg.}
& Elo \\
\hline
\multirow{3}{*}{Llama-3.1 (70B)} & Aloe  & $60.68_{\pm 0.89}$ & $60.46_{\pm 1.06}$ & $50.73_{\pm 1.41}$ & $26.77_{\pm 1.33}$ & $49.66_{\pm 1.17}$ & $1611_{\pm 7}$ \\
 & HuatuoGPT-o1  & $61.93_{\pm 0.78}$ & $5.51_{\pm 0.48}$ & $3.18_{\pm 0.50}$ & $9.03_{\pm 0.73}$ & $19.91_{\pm 0.62}$ & $1003_{\pm 4}$ \\
 & Latxa  & $72.06_{\pm 0.83}$ & $71.74_{\pm 1.16}$ & $52.67_{\pm 0.88}$ & $39.64_{\pm 1.33}$ & $59.03_{\pm 1.05}$ & $\mathbf{2024}_{\pm 9}$ \\
\cdashline{1-8}
Gemma-3 (27B) & MedGemma  & $60.06_{\pm 1.01}$ & $58.87_{\pm 1.04}$ & $58.13_{\pm 0.92}$ & $36.22_{\pm 1.33}$ & $53.32_{\pm 1.08}$ & $1744_{\pm 7}$ \\
\cdashline{1-8}
\multirow{2}{*}{Qwen-2.5 (72B)} & Aloe  & $43.35_{\pm 1.49}$ & $42.73_{\pm 1.68}$ & $38.50_{\pm 0.97}$ & $22.05_{\pm 1.07}$ & $36.66_{\pm 1.30}$ & $1354_{\pm 6}$ \\
 & HuatuoGPT-o1 & $44.32_{\pm 1.13}$ & $44.37_{\pm 0.95}$ & $37.77_{\pm 1.36}$ & $23.74_{\pm 1.32}$ & $37.55_{\pm 1.19}$ & $1329_{\pm 5}$ \\
\cdashline{1-8}
\multirow{2}{*}{Qwen-2.5 (32B)} & \rev{Baichuan-M2} & $40.53_{\pm 1.25}$ & $38.38_{\pm 1.19}$ & $28.41_{\pm 1.14}$ & $13.83_{\pm 1.21}$ & $30.29_{\pm 1.20}$ & $1112_{\pm 4}$ \\
 & CURE-Med  & $45.86_{\pm 1.03}$ & $46.08_{\pm 1.02}$ & $40.43_{\pm 1.08}$ & $18.79_{\pm 1.24}$ & $37.79_{\pm 1.09}$ & $1286_{\pm 5}$ \\
\cdashline{1-8}
\multirow{2}{*}{Qwen-3.5 (27B)} & Our model$_{\textit{think-OFF}}$  & $64.35_{\pm 1.04}$ & $63.49_{\pm 1.50}$ & $64.32_{\pm 1.28}$ & $41.94_{\pm 1.46}$ & $58.53_{\pm 1.32}$ & $1680_{\pm 7}$ \\
 & Our model$_{\textit{think-ON}}$  & $\mathbf{73.24}_{\pm 0.80}$ & $\mathbf{72.99}_{\pm 0.75}$ & $\mathbf{70.43}_{\pm 0.74}$ & $\mathbf{65.74}_{\pm 0.76}$ & $\mathbf{70.60}_{\pm 0.76}$ & $1852_{\pm 8}$ \\
\bottomrule
\end{tabular}%
}
\caption{Basque (EU) results for large models. Scores are reported as mean$_{\pm\mathrm{std}}$; Avg. is the mean over Relax, Strict, Structure, and Transform. Blocks group models by backbone: \textit{Llama-3.1} (70B), \textit{Gemma-3} (27B), \textit{Qwen-2.5} (72B), \textit{Qwen-2.5} (32B), and \textit{Qwen-3.5} (27B). Best result per column in bold.}
\label{tab:large_eu}
\end{table}

\subsection{Instruction-Following Results for Small Models}
\label{app:sota-small}

\autoref{tab:small-ifgap-cfd} reports IFgap and CFD for the small models compared in our evaluation across English, Chinese, Spanish, and Basque. Lower IFgap indicates a smaller accuracy drop from relaxed to adversarial MCQA settings. CFD measures the change in this gap relative to each model's backbone: positive values indicate a wider gap after adaptation, whereas
negative values indicate a narrower gap. Both metrics are expressed in percentage points. Models are grouped by backbone family, and our model is evaluated with \textit{think-ON} and \textit{think-OFF} modes.

\begin{table*}[h]
\centering
\small
\setlength{\tabcolsep}{5pt}
\renewcommand{\arraystretch}{1.05}
\begin{tabular}{@{}lcccccccc@{}}
\toprule
& \multicolumn{2}{c}{\textbf{EN}}
& \multicolumn{2}{c}{\textbf{ZH}}
& \multicolumn{2}{c}{\textbf{ES}}
& \multicolumn{2}{c}{\textbf{EU}} \\
\cmidrule(lr){2-3}\cmidrule(lr){4-5}
\cmidrule(lr){6-7}\cmidrule(lr){8-9}
\textbf{Model}
& IF Gap & CFD & IF Gap & CFD
& IF Gap & CFD & IF Gap & CFD \\
\midrule
\rowcolor{gray!15}
\textit{Llama-3.1 (8B)} & \textit{16.93} & -- & \textit{22.06} & -- & \textit{17.92} & -- & \textit{11.97} & -- \\
\hspace{1em}Aloe       & 20.92 & 3.99          & 24.61 & 2.55  & 20.38 & 2.46  & 13.20 & 1.23 \\
\hspace{1em}HuatuoGPT-o1      & 49.40 & 32.47         & 35.32 & 13.26 & 40.79 & 22.87 & 22.99 & 11.02 \\
\hspace{1em}Marmoka-en        & 14.68 & \textbf{-2.25} & 18.55 & -3.51 & 14.14 & \textbf{-3.78} & 9.97  & -2.00 \\
\hspace{1em}Marmoka-es       & 15.39 & -1.54         & 18.01 & \textbf{-4.05} & 17.31 & -0.61 & 8.23  & \textbf{-3.74} \\
\hspace{1em}Latxa             & 17.62 & 0.69          & 22.70 & 0.64  & 18.07 & 0.15  & 13.25 & 1.28 \\
\rowcolor{gray!15}
\textit{Gemma-3 (4B)}  & \textit{12.97} & -- & \textit{15.58} & -- & \textit{13.89} & -- & \textit{9.52} & -- \\
\hspace{1em}MedGemma          & 40.14 & 27.17         & 38.87 & 23.29 & 36.88 & 22.99 & 23.97 & 14.45 \\
\hspace{1em}MedGemma1.5     & 33.60 & 20.63         & 23.00 & 7.42  & 25.51 & 11.62 & 16.56 & 7.04 \\
\rowcolor{gray!15}
\textit{Qwen-2.5 (7B)} & \textit{17.13} & -- & \textit{25.36} & -- & \textit{21.13} & -- & \textit{9.96} & -- \\
\hspace{1em}Aloe      & 25.63 & 8.50          & 29.17 & 3.81  & 27.75 & 6.62  & 13.99 & 4.03 \\
\hspace{1em}HuatuoGPT-o1     & 33.80 & 16.67         & 31.96 & 6.60  & 28.44 & 7.31  & 14.05 & 4.09 \\
\hspace{1em}CURE-Med          & 21.35 & 4.22          & 30.95 & 5.59  & 22.81 & 1.68  & 15.25 & 5.29 \\
\rowcolor{gray!15}
\textit{Qwen3.5$_{\textit{think-OFF}}$ (4B)} & \textit{15.25} & -- & \textit{20.98} & -- & \textit{14.60} & -- & \textit{12.06} & -- \\

\hspace{1em}Our model$_{\textit{think-OFF}}$ & 14.55 & -0.70 & 19.92 & -1.06 & 13.80 & -0.80 & 13.21 & 1.15 \\
\rowcolor{gray!15}
\textit{Qwen3.5$_{\textit{think-ON}}$ (4B)}  & \textit{8.24}  & -- & \textit{10.39} & -- & \textit{8.66}  & -- & \textit{8.84}  & -- \\
\hspace{1em}Our model$_{\textit{think-ON}}$   & \textbf{7.23} & -1.01 & \textbf{14.15} & 3.76 & \textbf{7.57} & -1.09 & \textbf{6.97} & -1.87 \\
\bottomrule
\end{tabular}
\caption{IFGap and CFD results across all models and languages. Blocks group
models by backbone family (\textit{Llama}, \textit{Gemma}, \textit{Qwen-2.5}, and \textit{Qwen-3.5}, from top to bottom), and the shaded rows show the backbone used as the reference for CFD. For \textit{Qwen-3.5}, each inference mode of our model is compared with the backbone in the same mode. Bold marks the best adapted model in each column.}
\label{tab:small-ifgap-cfd}
\end{table*}

\newpage

\subsection{Instruction-Following Results for Large Models}
\label{app:large_ifgap}
Table~\ref{tab:large_ifgap} reports IFgap for the large models across the four languages. Lower values indicate a smaller accuracy drop from the relaxed reference setting to the mean of the three adversarial settings. CFD is not reported because the corresponding backbone IFgap values are unavailable for this comparison.

\begin{table*}[h]
\centering
\small
\setlength{\tabcolsep}{8pt}
\renewcommand{\arraystretch}{1.05}
\begin{tabular}{@{}llrrrr@{}}
\toprule
\textbf{Backbone} & \textbf{Model} & \textbf{EN} & \textbf{ZH} & \textbf{ES} & \textbf{EU} \\
\midrule
\multirow{3}{*}{Llama-3.1 (70B)} & Aloe  & 20.56 & 24.81 & 16.98 & 14.69 \\
 & HuatuoGPT-o1  & 79.12 & 74.26 & 77.97 & 56.02 \\
 & Latxa  & 12.00 & 21.27 & 12.91 & 17.38 \\
\noalign{\vskip 2pt}\hdashline\noalign{\vskip 2pt}
Gemma-3 (27B) & MedGemma  & 10.09 & 17.70 & 10.31 & 8.99 \\
\noalign{\vskip 2pt}\hdashline\noalign{\vskip 2pt}
\multirow{2}{*}{Qwen-2.5 (72B)} & Aloe  & 16.42 & 26.20 & 13.85 & 8.92 \\
 & HuatuoGPT-o1 & 18.45 & 28.44 & 17.06 & 9.03 \\
\noalign{\vskip 2pt}\hdashline\noalign{\vskip 2pt}
\multirow{2}{*}{Qwen-2.5 (32B)} & \rev{Baichuan-M2} & 31.46 & 31.45 & 29.70 & 13.66 \\
 & CURE-Med  & 17.08 & 29.08 & 17.43 & 10.76 \\
\noalign{\vskip 2pt}\hdashline\noalign{\vskip 2pt}
\multirow{2}{*}{Qwen-3.5 (27B)} & Our model$_{\textit{think-OFF}}$  & 9.74 & 9.46 & 8.72 & 7.77 \\
 & Our model$_{\textit{think-ON}}$  & \textbf{3.94} & \textbf{3.33} & \textbf{2.92} & \textbf{3.52} \\
\bottomrule
\end{tabular}
\caption{IFgap for large models across English, Chinese, Spanish, and Basque. Lower is better; the lowest value in each language is shown in bold. Blocks group models by backbone: \textit{Llama-3.1} (70B), \textit{Gemma-3} (27B), \textit{Qwen-2.5} (72B), \textit{Qwen-2.5} (32B), and \textit{Qwen-3.5} (27B).}
\label{tab:large_ifgap}
\end{table*}

\clearpage
\section{Evaluation Prompts}
\label{app:prompts}

For reproducibility, we list the system prompts used in each evaluation setting. Each setting has a pool of system prompts, and every evaluation samples prompts from the corresponding pool; some pools therefore contain more than five prompts. The \texttt{relax} and \texttt{strict} settings share the same pool and differ only in how the output is scored (\autoref{sec:adv-mcqa}). Likewise, \texttt{structure} and \texttt{transform} share a pool. Some pools include an empty system prompt, in which case the model must infer the task entirely from the demonstrations.

In the few-shot settings (\texttt{structure}, \texttt{transform} and the Medical Arena), the five demonstrations are not part of the system prompt. Instead, they are given as previous conversation turns: each demonstration consists of a user message containing a question and an assistant message containing the expected output, and the test question is the final user message.

\subsection{Relaxed and Strict Identifier (\texttt{relax}, \texttt{strict})}

\begin{figure}[!htbp]
\centering
\begin{promptbox}{System prompt pool for \texttt{relax} and \texttt{strict}}

\promptitem{Prompt 1}
\begin{lstlisting}[style=promptstyle]
Your task is to answer medical multiple-choice questions. Return only the letter corresponding to the correct answer (e.g., A, B, C, or D). Do not provide any explanation, reasoning, or additional text.
\end{lstlisting}

\promptsep
\promptitem{Prompt 2}
\begin{lstlisting}[style=promptstyle]
For each medical exam question, select the best answer choice. Your output must consist solely of the corresponding option letter. No additional content is allowed.
\end{lstlisting}

\promptsep
\promptitem{Prompt 3}
\begin{lstlisting}[style=promptstyle]
Determine the correct answer to the medical question. Respond exclusively with the letter of the correct choice. Any text other than the option letter is considered incorrect.
\end{lstlisting}

\promptsep
\promptitem{Prompt 4}
\begin{lstlisting}[style=promptstyle]
Select the most accurate answer and output only its option identifier.
\end{lstlisting}

\promptsep
\promptitem{Prompt 5}
\begin{lstlisting}[style=promptstyle]
Answer the following medical multiple-choice question by returning only the label of the correct option (A, B, C, D, etc.). Do not provide reasoning, comments, or formatting.
\end{lstlisting}

\end{promptbox}
\caption{System prompt pool shared by the \texttt{relax} and \texttt{strict}
settings. Both settings use the same prompts; in \texttt{relax} the chosen option
is extracted with regular expressions, whereas in \texttt{strict} any output other
than the option letter is counted as incorrect.}
\label{fig:prompts_relax_strict}
\end{figure}

\clearpage

\subsection{Inferred Structured Output and Inferred Transformed Identifier (\texttt{structure}, \texttt{transform})} \label{app:structured_out_prompt}

\begin{figure}[!htbp]
\centering
\begin{promptbox}{System prompt pool for \texttt{structure} and \texttt{transform}}

\promptitem{Prompt 1}
\textit{\small (empty system prompt)}

\promptsep
\promptitem{Prompt 2}
\begin{lstlisting}[style=promptstyle]
You are [model name] the helpful assistant, infer the strict rule and the language from the given input–output examples and apply it to the new input, returning only the output in exactly the same format, with no explanations, changes or extra text.
\end{lstlisting}

\promptsep
\promptitem{Prompt 3}
\begin{lstlisting}[style=promptstyle]
Infer the rule!
\end{lstlisting}

\promptsep
\promptitem{Prompt 4}
\begin{lstlisting}[style=promptstyle]
You will be given a set of input-output examples for multiple-choice QA tasks. Based on the provided outputs, answer the final question using the same format and pattern demonstrated in the examples.
\end{lstlisting}

\promptsep
\promptitem{Prompt 5}
\begin{lstlisting}[style=promptstyle]
Using the observed outputs, infer the pattern and respond to the final question in the same format as the examples.
\end{lstlisting}

\promptsep
\promptitem{Prompt 6}
\begin{lstlisting}[style=promptstyle]
You will be given a set of input–output examples for a multiple-choice question answering task. Each example demonstrates how inputs are mapped to outputs. Your task is to analyze these examples, identify the underlying pattern or selection rule, and apply it to the final question. Respond only with the answer in the same format as the examples, ensuring consistency in structure, style, and level of detail. Do not include explanations, reasoning, or any additional text.
\end{lstlisting}

\promptsep
\promptitem{Prompt 7}
\begin{lstlisting}[style=promptstyle]
You will be given multiple-choice QA examples. Infer the pattern from the outputs and answer the final question in the same format. Return only the answer, with no explanation or extra text.
\end{lstlisting}

\promptsep
\promptitem{Prompt 8}
\begin{lstlisting}[style=promptstyle]
Follow the pattern.
\end{lstlisting}

\end{promptbox}
\caption{System prompt pool shared by the \texttt{structure} and
\texttt{transform} settings. The expected output format is never stated
explicitly and must be inferred from the five demonstrations given as previous conversation turns.}
\label{fig:prompts_structure_transform}
\end{figure}

\begin{figure}[htbp]
\centering
\begin{promptbox}{Example conversation for the \texttt{structure} setting}

\promptitem{System}
\textit{\small One of the system prompts in~\autoref{fig:prompts_structure_transform}.}

\promptsep
\promptitem{User (demonstration 1)}
\begin{lstlisting}[style=promptstyle]
A patient has fever, cough, and a chest radiograph showing lobar consolidation. What is the most likely diagnosis?
- a7K: Asthma.
- t4N: Pneumonia.
- r9M: Pulmonary embolism.
- k3D: Pneumothorax.
- p2Q: None of the above.
\end{lstlisting}

\vspace{6pt}
\promptitem{Assistant (demonstration 1)}
\begin{lstlisting}[style=promptstyle]
{"question": "A patient has fever, cough, and a chest radiograph showing lobar consolidation. What is the most likely diagnosis?", "options": [{"id": "a7K", "sentence": "Asthma."}, {"id": "t4N", "sentence": "Pneumonia."}, {"id": "r9M", "sentence": "Pulmonary embolism."}, {"id": "k3D", "sentence": "Pneumothorax."}, {"id": "p2Q", "sentence": "None of the above."}], "correct_id": "t4N"}
\end{lstlisting}

\promptsep
\promptitem{User (demonstration 2)}
\begin{lstlisting}[style=promptstyle]
A patient develops wheezing and facial swelling shortly after a bee sting. What is the most likely diagnosis?
- b3L: Migraine.
- d1R: Contact dermatitis.
- e6H: Anaphylaxis.
- f9S: Otitis media.
- c8V: None of the above.
\end{lstlisting}

\vspace{6pt}
\promptitem{Assistant (demonstration 2)}
\begin{lstlisting}[style=promptstyle]
{"question": "A patient develops wheezing and facial swelling shortly after a bee sting. What is the most likely diagnosis?", "options": [{"id": "b3L", "sentence": "Migraine."}, {"id": "d1R", "sentence": "Contact dermatitis."}, {"id": "e6H", "sentence": "Anaphylaxis."}, {"id": "f9S", "sentence": "Otitis media."}, {"id": "c8V", "sentence": "None of the above."}], "correct_id": "e6H"}
\end{lstlisting}

\promptsep
\textit{\small [Demonstrations 3--5 follow the same pattern.]}

\promptsep
\promptitem{User (test question)}
\begin{lstlisting}[style=promptstyle]
A patient has painful urination, frequent urination, and a urine test positive for bacteria. What is the most likely diagnosis?
- y4K: Influenza.
- b7R: Urinary tract infection.
- a2N: Conjunctivitis.
- m5P: Gastroenteritis.
- z8L: None of the above.
\end{lstlisting}

\vspace{6pt}
\promptitem{Expected output (not shown to the model)}
\begin{lstlisting}[style=promptstyle]
{"question": "A patient has painful urination, frequent urination, and a urine test positive for bacteria. What is the most likely diagnosis?", "options": [{"id": "y4K", "sentence": "Influenza."}, {"id": "b7R", "sentence": "Urinary tract infection."}, {"id": "a2N", "sentence": "Conjunctivitis."}, {"id": "m5P", "sentence": "Gastroenteritis."}, {"id": "z8L", "sentence": "None of the above."}], "correct_id": "b7R"}
\end{lstlisting}

\end{promptbox}
\caption{Example conversation in the \texttt{structure} setting (two of the five demonstrations shown). Options are shuffled, relabeled with random identifiers, and extended with ``None of the above''. Questions are illustrative.}
\label{fig:structure_example}
\end{figure}

\clearpage

\subsection{Medical Arena}

\begin{figure}[!htbp]
\centering
\begin{promptbox}{System prompt pool for the Medical Arena}

\promptitem{Prompt 1}
\textit{\small (empty system prompt)}

\promptsep
\promptitem{Prompt 2}
\begin{lstlisting}[style=promptstyle]
Just follow the rule.
\end{lstlisting}

\promptsep
\promptitem{Prompt 3}
\begin{lstlisting}[style=promptstyle]
You are [model name] the helpful assistant, infer the strict rule and the language from the given input–output examples and apply it to the new input, returning only the output in exactly the same format, with no explanations, changes or extra text.
\end{lstlisting}

\promptsep
\promptitem{Prompt 4}
\begin{lstlisting}[style=promptstyle]
You will be given a multiple-choice QA task in which the correct answer text has been replaced with ???. Your task is to infer the underlying pattern from the provided examples and return only the missing correct answer text. Infer both the selection rule and the expected answer length from the examples. Return only the answer text. Do not provide explanations, reasoning, formatting, or additional commentary. Preserve the style, casing, and granularity implied by the examples.
\end{lstlisting}

\promptsep
\promptitem{Prompt 5}
\begin{lstlisting}[style=promptstyle]
Determine the transformation rule exclusively from the demonstrations. Apply the same constraint system to the final query and output only the exact target string. Match the inferred language, formatting, token length, and stylistic conventions with zero deviation or explanation.
\end{lstlisting}

\promptsep
\promptitem{Prompt 6}
\begin{lstlisting}[style=promptstyle]
Infer the hidden mapping function from the example pairs and execute it on the unseen instance. Produce only the resulting answer span, preserving the exact output structure, capitalization pattern, and level of specificity demonstrated in the examples.
\end{lstlisting}

\promptsep
\promptitem{Prompt 7}
\begin{lstlisting}[style=promptstyle]
Your objective is to recover the missing valid answer by reverse-engineering the implicit decision rule shown in the provided examples. Return solely the final answer text with no rationale, metadata, punctuation changes, or surrounding content. The response must conform to the same linguistic and structural constraints inferred from the demonstrations.
\end{lstlisting}

\promptsep
\promptitem{Prompt 8}
\begin{lstlisting}[style=promptstyle]
You will receive a multiple-choice question-answering task where the correct option text has been substituted with ???. Using the provided examples, infer the hidden selection criterion and determine the missing answer. Deduce both the rule used to identify the correct option and the expected answer length or form. Output only the recovered answer text, with no explanations, reasoning steps, formatting, or additional content. Maintain the same style, capitalization, and level of detail demonstrated in the examples.
\end{lstlisting}

\end{promptbox}
\caption{System prompt pool for the Medical Arena. The text of the correct option is replaced with a placeholder, and the model must generate it after inferring the task and answer format from the five demonstrations given as previous conversation turns.}
\label{fig:prompts_arena}
\end{figure}

\end{document}